\documentclass[10pt]{article} 
\usepackage[preprint]{tmlr}

\usepackage{amsmath,amsfonts,bm}

\def\eqref#1{equation~\ref{#1}}

\def\1{\bm{1}}

\DeclareMathAlphabet{\mathsfit}{\encodingdefault}{\sfdefault}{m}{sl}
\SetMathAlphabet{\mathsfit}{bold}{\encodingdefault}{\sfdefault}{bx}{n}

\usepackage{hyperref}
\usepackage{url}
\usepackage{amsmath,amssymb,amsthm}
\usepackage{bm}
\usepackage{booktabs}
\usepackage{graphicx}
\usepackage[table]{xcolor}
\usepackage{enumitem}
\usepackage{float}
\usepackage{subcaption}
\usepackage{placeins}
\usepackage{algorithm}
\usepackage{algpseudocode}
\usepackage{comment}

\newtheorem{property}{Property}
\newtheorem{proposition}[property]{Proposition}
\newtheorem{lemma}[property]{Lemma}

\newcommand{\ours}{ZeMAG}

\newcommand{\pmse}[1]{{\scriptsize$\pm$#1}}

\graphicspath{{./}}
\newcommand{\discussionfigure}[6]{%
    \begin{figure}[!htbp]
        \centering
        \includegraphics[width=\linewidth]{#1}
        \caption{#3}
        \label{#4}
        \par\bigskip
        \includegraphics[width=\linewidth]{#2}
        \caption{#5}
        \label{#6}
    \end{figure}}

\title{Zero-Shot Multi-Agent Graph Reinforcement Learning for Distributed Active Voltage Control}

\author{\name Chijioke Eze \email chijioke.eze@rwth-aachen.de \\
\addr RWTH Aachen University
      \AND
      \name Antonello Monti \email amonti@eonerc.rwth-aachen.de \\
      \addr RWTH Aachen University \\
      Institute for Automation of Complex Power Systems}

\def\month{MM}  
\def\year{YYYY} 
\def\openreview{\url{https://openreview.net/forum?id=XXXX}} 

\begin{document}

\maketitle

\begin{abstract}
Multi-agent reinforcement learning (MARL) has emerged as a promising approach to active voltage control in distribution networks, with controllable devices (e.g. photovoltaic inverters) treated as agents that keep voltages within limits. However, existing distributed policies are trained and evaluated on one network, so each new network needs its own simulator and training. A graph policy that observes only an agent's control zone could avoid this through zero-shot transfer, since it runs on any network. Yet running on a network does not mean controlling it. Through controlled experiments, we trace transfer failures not to the networks' structure but to quantities whose scale differs between them: the observations, the action range, and the loading relative to inverter capacity. To address these failures, we propose \ours{}, an inductive graph policy that observes each zone relative to its own references and acts at its training action range. For transfers with excessive commands, which heavier loading can cause, we add a model-free self-calibrating action gain that scales commands down using online voltage feedback and improves every such transfer in our experiments. We evaluate \ours{} on the 33-, 141-, and 322-bus networks, with 6 to 38 agents. It matches or exceeds state-of-the-art MARL methods on its training network and transfers zero-shot in all six directions. In both directions between the 141- and 322-bus networks, the transferred policy regulates voltage as well as or better than every baseline trained on the target network.
\end{abstract}

\section{Introduction}
\label{sec:intro}

As power systems decarbonize, distribution networks now host a growing amount of rooftop photovoltaic (PV) generation. While this is beneficial to the environment, it also comes with some challenges. For instance, at high PV generation and low load, reverse power flow can raise bus voltages above their admissible band, while heavy load can pull them below it \citep{zeraati2019voltage}. Further, rapidly varying irradiance can cause voltage swells and sags too fast for slowly responding equipment, such as tap changers and switchable capacitors, to follow, though the PV inverters themselves can inject or absorb reactive power quickly \citep{turitsyn2011options}. For a secure operation, interconnection standards now mandate this capability: IEEE Std 1547-2018 requires distributed energy resources to be capable of regulating voltage by changing their reactive power \citep{photovoltaics2018ieee}. Active voltage control (AVC) coordinates such resources and other voltage-regulating devices across the network to keep all bus voltages within limits \citep{barr2015integration}. 

Traditionally, AVC is handled by optimal power flow (OPF) \citep{gan2013optimal} or droop control \citep{jahangiri2013distributed} methods. OPF-based control assumes a detailed network model, measurements at every bus, and reliable communication, which makes it difficult to apply when PV output varies quickly \citep{zeraati2019voltage}, whereas droop control acts on local measurements only and therefore cannot guarantee optimal control \citep{turitsyn2011options}. As \citet{wang2021multi} note, multi-agent reinforcement learning (MARL) is model-free and its policies respond quickly to changes in PV output. They cast distributed AVC as a decentralized partially observable Markov decision process (Dec-POMDP) \citep{oliehoek2016concise}, in which every inverter is treated as an agent that acts on the measurements of its zone, and released the MAPDN benchmark, on which they evaluated seven MARL algorithms. On this benchmark, T-MAAC \citep{wang2022stabilizing} and TPA \citep{xu2024temporal} have since improved control with Transformers \citep{vaswani2017attention} and temporal prototype-based policies, respectively, as have methods based on graph neural networks (GNNs) \citep{mu2023graph, eze2026graph}.

These policies, however, are trained in simulation on one network and evaluated on the same network. Deploying such a policy on another network requires building an accurate simulator of that network, whose line parameters may be highly uncertain \citep{wang2021multi}, and training again. \emph{Zero-shot transfer} removes this per-network cost: a policy trained on one network (or many networks), the source, and then deployed on other networks, the targets, which it did not see during training and which differ from it in both structure and feature distributions. The policy is not fine-tuned and does not use a power flow model of the target. Training on a single network makes this a strong form of zero-shot generalization, in which the policy must extrapolate beyond the environments it was trained on \citep{kirk2023_zero_shot_survey}.

Despite its benefits, zero-shot transfer has received little attention in AVC. For instance, the policy networks of the MAPDN baselines \citep{wang2021multi}, and state-of-the-art methods such as T-MAAC \citep{wang2022stabilizing}, TPA \citep{xu2024temporal}, and MAGRL \citep{mu2023graph} cannot run on another network unchanged as the size or encoding of their input is fixed by the training network. Robustness studies likewise remain on the training network, changing only its topology \citep{mu2023graph, eze2026graph, gao2026data, sun2026kan}. An exception, GRAS-AVC, deploys a centralized graph policy on held-out networks, but its AC selector requires the target's network model at every step \citep{jin2026telemetry}.

Running on another network is necessary but not sufficient for controlling it; for instance, graph policies for energy-storage dispatch have been reported to degrade substantially under zero-shot transfer between distribution systems \citep{gao2026topology}. Part of the difficulty is that distribution networks differ not only in topology and size but also in voltage level, scale of their measurements, phase shifts of their transformers, and in loading relative to inverter capacity. The three networks in the MAPDN benchmark show these differences: they have 33 to 322 buses and 6 to 38 inverters \citep{wang2021multi}. Two of these networks are single medium-voltage feeders; the third, a 110/20/0.4\,kV system whose inverters are connected to 22 low-voltage feeders, differs most: the spread of its power measurements is more than an order of magnitude smaller than on the other two feeders, and its transformers shift voltage angles. These differences matter because control runs in a closed loop under strict voltage limits, where a small systematic bias in the actions can accumulate into sustained violations. We therefore ask what causes transfer to fail in AVC of power distribution networks (a networked dynamical system with hard constraints), and what a distributed policy needs, beyond running on a new network, to control it.

Motivated by the above findings and challenges, we introduce \ours{} (zero-shot multi-agent graph policies), a MARL method, in which every agent runs an inductive graph policy on the subgraph of its control zone \citep[as in][]{eze2026graph}. Specifically, \ours{} policy network receives only bus states, without zone indices or agent-specific feature channels, and its parameters do not depend on the number of buses, zones, or agents, so the same weights apply to networks of any size and topology, and to the same network after it is reconfigured. The policy can thus run on any network; however, we find that transfer can still fail because of differences in scale between networks. \ours{} addresses these differences by feeding each agent a zone-relative observation (ZRO), invariant to power scale, voltage level, and uniform phase shifts, and acts at its training action range, the only range at which every command means the same fraction of an inverter's reactive power capability as in training. When the commands of a transferred policy are too large, for instance because its training range is unknown or the target is more heavily loaded relative to inverter capacity, a model-free self-calibrating action gain scales them down: each agent lowers its gain for injections, or for absorption, whenever its own commands in that direction push its zone further outside the band. The main contributions of this work as follows.
\begin{itemize}[leftmargin=*]
    \item Through controlled experiments on the three MAPDN networks, we trace transfer failures to quantities whose scale differs between networks, rather than to their structure: observations, action range, and loading relative to inverter capacity. Changing how the policy uses the structure, by adding line parameters or changing the readout, does not consistently improve transfer.
    \item We propose \ours{}, whose inductive policy network, zone-relative observations, and deployment at the training action range let agents trained on one network control networks of other sizes, topologies, voltage levels, and feature distributions. During training, \ours{}'s actor objective evaluates the critic at the executed, squashed command rather than at the unsquashed one used in the public implementations of the MAPDN benchmark \citep{wang2021multi} and methods built on it such as \citep{wang2022stabilizing, xu2024temporal}. Doing so raised the mean controllable rate (CR) under transfer in five of the six directions we evaluated.
    \item We introduce a model-free self-calibrating action gain that scales down an agent's commands when they push its zone further outside the voltage band, using only the agent's observations, without retraining. We prove that it preserves the direction of every command, keeps it within the inverter's capability, and leaves every episode without such a push unchanged. Empirically, it improves every transfer with excessive commands and changes CR by less than 0.4 points elsewhere.
    \item We perform extensive experiments against state-of-the-art MARL baselines and a recently published centralized zero-shot method. \ours{}  matches or exceeds the baselines' CR on its training network and transfers zero-shot in all six directions, in two of them as well as or better than every baseline trained on the target and, into the 322-bus network, well above the existing zero-shot method.
\end{itemize}

\section{Related work}
\label{sec:related}

\textbf{Classical voltage control.}
For voltage control, OPF dispatches the inverters' reactive power centrally, by minimizing an objective, such as power loss, subject to the power flow equations and voltage limits \citep{gan2013optimal}. Droop control, by contrast, sets each inverter's reactive power from its terminal voltage through a piecewise-linear characteristic, the voltage-reactive power (``volt-var'') mode of IEEE Std 1547-2018 \citep{photovoltaics2018ieee}, without communication between inverters. Its parameters, which define a deadband and a slope, are set at installation \citep{jahangiri2013distributed}. The outcome of droop control depends on these parameters, which do not adapt when operating conditions or the topology change: a shallow slope keeps the control stable but can leave large steady-state voltage errors, whereas a steep one reduces these errors but can cause voltage oscillations after sudden cloud cover or a topology change \citep{singhal2019real}. Distributed variants lie between OPF and droop control: OPF can be solved by distributed optimization in which neighboring areas exchange boundary information instead of reporting to a central coordinator \citep{zheng2016fully}, and inverters can coordinate their reactive power by communicating with their neighbors \citep{zeraati2019voltage}. Unlike OPF and its distributed variants, \ours{} uses neither a power flow model nor communication between zones at execution and compared to droop based methods, each agent acts on the measurements of its whole zone, and its response is learned rather than set by parameters fixed at installation.

\textbf{MARL for active voltage control.}
MARL methods for voltage control in distribution networks have assigned one agent to each region \citep{cao2021data,liu2021online} or to each PV inverter \citep{cao2020multi}; \citet{wang2021multi} follow the latter in their Dec-POMDP formulation of AVC. They released the MAPDN benchmark with three networks, on which multi-agent deep deterministic policy gradient (MADDPG; \citealp{lowe2017multi}) generally performed well across scenarios. Later work improved the agents' representations and training. T-MAAC encodes the buses of a zone with adjacency-masked self-attention and adds a self-supervised auxiliary task to stabilize training \citep{wang2022stabilizing}. TPA adds temporal prototypes so that policies trained on half-day episodes remain effective over long operation cycles \citep{xu2024temporal}. Graph critics have also been employed to model the coupling between agents during training: MAGRL applies graph convolutions to the agents' observations and actions over the network topology \citep{mu2023graph}, and later critics use graph attention over the topology together with reactive power--voltage sensitivities \citep{luo2025domain} or over the real-time topology \citep{sun2026kan}. Graph actors, unlike graph critics, process the zone at execution, either combined with a Transformer \citep{zhang2024physics} or as one GNN shared by all agents on the subgraph of each zone \citep{eze2026graph}. Further, the actor objectives of the public implementations of MAPDN evaluate the critic at the unsquashed rather than the executed command and those of methods built on it, including T-MAAC and TPA inherits. To our knowledge, no work built on this reports a correction. Unlike these works, \ours{} evaluates the critic at the executed command (Section~\ref{sec:training}), and we show its effect on the training network and under transfer.

\textbf{Transfer across distribution networks.}
The methods above are trained and evaluated on the same network, and most of their policies cannot run on another network unchanged. The policy networks of the MAPDN baselines \citep{wang2021multi} and of MAGRL \citep{mu2023graph} receive a flat vector of the zone's measurements, whose dimension is fixed by the training network. Similarly, in their public implementations, those of T-MAAC \citep{wang2022stabilizing} and TPA \citep{xu2024temporal} append to every bus a one-hot index of its zone, with one entry per zone of the training network. The zone-subgraph policy network of \citet{eze2026graph} depends on neither but was evaluated on its training network. Although it can process other networks, it is not designed to transfer under out-of-distribution shifts between networks, such as differences in measurement scales, action range, and loading.  Robustness studies change the topology of the training network itself, by reconfiguring lines \citep{gao2026data, eze2026graph,sun2026kan} or removing buses and lines \citep{mu2023graph}. TPA goes beyond the training network by reusing prototypes learned on the 322-bus network while training a new policy on the 141-bus network \citep{xu2024temporal}. GRAS-AVC \citep{jin2026telemetry} goes further by training one centralized graph policy on seven networks and deploying it on held-out networks that it did not see during training. Their policy proposes a learned residual on top of droop control, and at every step an AC selector uses AC power flow to predict the voltage risk of this proposal and of droop control alone and executes the safer of the two. This requires the target's network model and a state estimate, and its zero-shot performance remains far below that of a controller trained on the target. Unlike GRAS-AVC, \ours{} trains distributed agents on a single network\footnote{Although, not the focus of the current work, \ours{} can also be trained with a graph critic to enable multi-network training} and learn a generalized policy that can be deployed to other networks without their models or state estimates. \ours{} policy also runs on reconfigured topologies by construction (Property~\ref{prop:topo}), and we measure its control on looped and radial versions of the 33-bus network without retraining.

\textbf{Zero-shot transfer of graph policies.}
In other domains, shared policies over graphs or entity sets transfer zero-shot to other cities \citep{gammelli2021graph} and team sizes \citep{hu2021updet}, and, after training on many graphs, to larger road networks \citep{devailly2021ig} and unseen morphologies \citep{huang2020one}. The last two, like GRAS-AVC, train on many graphs, whereas we train on a single network and do not use data from the target, so our policy must extrapolate beyond its training environment. \citet{kirk2023_zero_shot_survey}, in their survey of zero-shot generalization in single-agent reinforcement learning, argue that such extrapolation needs stronger inductive biases. They recommend stating these biases explicitly, together with the variation they address. Property~\ref{prop:units} states the invariance of ZRO in this way.

\textbf{Generalization of GNNs across graphs.}
GNNs share their parameters across nodes and are therefore defined on graphs of any size, and an inductive approach lets a trained model generalize to new graphs whose nodes carry the same kinds of features \citep{hamilton2017inductive}. Whether performance carries over is a separate question. Transferability theory bounds the change of a GNN's output between graphs that discretize the same underlying space \citep{levie2021transferability} or are obtained from the same graphon \citep{ruiz2020graphon}. \citet{yehudai2021local} show that size generalization can fail when the distribution of local patterns, which include node features, differs between training and test graphs. Remedies for such shifts assume a model of how graphs are generated \citep{bevilacqua2021size}, use data from the test domain \citep{yehudai2021local}, or regularize against simulated size shifts \citep{buffelli2022sizeshiftreg}. However, in our networks, the shifts that matter are not structural: changing how the policy uses the structure did not improve transfer consistently and failures stem instead from quantities whose scale differs between networks (Section~\ref{sec:causes}).

Extrapolation also depends on how the input is represented. \citet{xu2020neural} provide theoretical and empirical evidence that GNNs extrapolate algorithmic tasks well when the architecture or input representation encodes the task's nonlinearities. In some domains, node features are normalized by construction; for example, joint positions are represented together with their allowed range and normalized to $[0, 1]$ \citep{huang2020one}. Power system measurements have no such fixed range: their scale and reference differ between networks and, because power systems are hierarchical, between zones of the same network too. Thus, ZRO supplies this normalization from zone-local references. It changes the input representation rather than the architecture and needs neither a model of how graphs are generated nor data from the target. Normalizing with dataset statistics would instead need target data, and network-wide statistics would leave zone-specific shifts, such as those of upstream transformers.

\textbf{Correcting excessive actions at deployment.}
In MARL for AVC, safety has been addressed with a centralized safety layer that corrects joint actions using a learned voltage model and the observations of all agents \citep{shi2023multi}, and with constrained MARL, which imposes the voltage constraint during training \citep{qu2024safety}. More generally, a shield corrects an agent's action only when it would violate a safety specification, using an abstraction of the environment's dynamics to plan ahead \citep{alshiekh2018safe}. These approaches rely on a model or act during training; an agent can instead adapt its behavior during deployment. \citet{kirk2023_zero_shot_survey} count adaptation within a single test episode as compatible with zero-shot policy transfer, unlike adaptation across test episodes, and consider fast online adaptation suited to stronger forms of variation, such as changes in the transition dynamics. Our self-calibrating action gain is such an adaptation: each agent scales down its own commands when they push its zone further outside the band, without a model, the observations of other zones, or retraining, and its gains restart in every episode. 

\section{Preliminaries}
\label{sec:prelim}

\subsection{Active voltage control on distribution networks}
\label{sec:avc}

A distribution network is a graph $\mathcal{G} = (\mathcal{V}, \mathcal{E})$ whose nodes are buses and whose edges are lines and transformers; a substation bus connects it to the upstream grid. At each time step, bus $j$ has a voltage magnitude $V_j$ in per unit (p.u.) of its nominal value, a voltage angle $\theta_j$, and a net active and reactive power demand $P_j$ and $Q_j$ (consumption positive, generation negative). The voltages follow from the demand through the AC power flow equations \citep{wang2021multi}. PV inverters are connected to a subset of the buses. Inverter $m$ has an apparent power rating $S_m$, produces active power $p_m$, and can inject ($q_m > 0$) or absorb ($q_m < 0$) reactive power within its reactive power capability, $|q_m| \le \sqrt{S_m^2 - p_m^2}$ \citep{jahangiri2013distributed}. Injecting reactive power raises the voltages of nearby buses, and absorbing it lowers them. AVC sets the inverters' reactive power so that all bus voltages remain within the band $[v_{\mathrm{lo}}, v_{\mathrm{up}}] = [0.95, 1.05]$\,p.u.\ while using little reactive power.

\subsection{Graph neural networks}

A message-passing GNN updates the embedding of every node from the embeddings of its neighbors with functions shared by all nodes \citep{hamilton2017inductive}. Because its parameters do not depend on the number of nodes, one GNN is defined on graphs of any size, and its node embeddings are equivariant to a relabeling of the nodes. We use the GATv2 layer \citep{brody2022attentive}, which updates node $i$ with neighborhood $\mathcal{N}(i)$, including $i$ itself, as
\begin{equation}
    \label{eq:gatv2}
    e_{ij} = \mathbf{c}^\top \mathrm{LeakyReLU}\big(\mathbf{W}_1 \mathbf{h}_i + \mathbf{W}_2 \mathbf{h}_j\big), \qquad
    \alpha_{ij} = \frac{\exp e_{ij}}{\sum_{j' \in \mathcal{N}(i)} \exp e_{ij'}}, \qquad
    \mathbf{h}_i' =\sum_{j \in \mathcal{N}(i)} \alpha_{ij} \mathbf{W}_2 \mathbf{h}_j,
\end{equation}
where $\mathbf{h}_i$ is the embedding of node $i$, $e_{ij}$ is the score of neighbor $j$, $\alpha_{ij}$ is the attention weight, $\mathbf{h}_i'$ is the updated embedding, and the weight matrices $\mathbf{W}_1$ and $\mathbf{W}_2$ and the vector $\mathbf{c}$ are learned (biases omitted). Because $\mathbf{c}$ is applied after the nonlinearity, the ranking of neighbors can depend on the receiving node, which makes the attention dynamic, a strictly more expressive form than static attention, in which every node ranks its neighbors in the same order \citep{brody2022attentive}.

\subsection{Problem formulation}
\label{sec:decpomdp}

\begin{figure}
    \centering
    \includegraphics{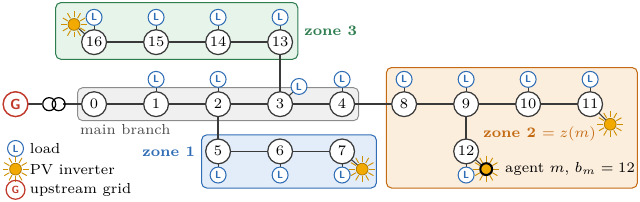}
    \caption{A toy distribution network with three control zones. Bus 0 connects to the upstream grid (G) through a transformer, and buses 0 to 4 form the main branch. A zone consists of the buses between its terminal buses and its coupling point on the main branch; zone 2, for example, joins the paths from buses 11 and 12 to bus 4. Agent $m$ controls the inverter at bus $b_m = 12$ in zone $z(m) =2$; its observation $o_m$ is the measurements of zone 2, which it shares with the agent at bus 11. Each bus except bus 0 carries a load (L).}
    \label{fig:network}
\end{figure}

Following the distributed setting of \citet{wang2021multi}, we model AVC as a Dec-POMDP \citep{oliehoek2016concise} with a set $\mathcal{M}$ of $M$ agents, one per PV inverter. Agents are organized in control zones, disjoint connected groups of buses that each contain at least one inverter. In our experiments, the zones are those of MAPDN \citep{wang2021multi}, which group the buses off the main branch by their path to it (Figure~\ref{fig:network}). Agent $m$ controls the inverter at bus $b_m$ in zone $z(m)$. Its observation $o_m$ consists of the measurements of its zone, which the network operator collects and sends to every agent of the zone. Agent $m$ outputs a command $a_m \in [-1, 1]$, which is executed as the reactive power 
\begin{equation}
    \label{eq:action-map}
    q_m = \bar a \, a_m \sqrt{S_m^2 - p_m^2},
\end{equation}
where $\bar a \in (0,1]$ is the action range. The range is set per network, according to its loading capacity to ensure safe operation. The state comprises the net demands $P_j$ and $Q_j$, the PV generation, the reactive powers of the previous step, and the bus voltage magnitudes and angles. The MAPDN environment \cite{wang2021multi} simulates the transitions, which follow the power flow under exogenous load and PV profiles. All agents receive the shared reward
\begin{equation}
    \label{eq:reward}
    r_t = -\frac{1}{|\mathcal{V}|} \sum_{j \in \mathcal{V}} \ell_v(V_{j,t}) -\lambda_q \frac{1}{M} \sum_{m \in \mathcal{M}} |q_{m,t}|,
\end{equation}
where $V_{j,t}$ is the voltage of bus $j$ at step $t$, $q_{m,t}$ is the reactive power of inverter $m$, $\ell_v(V) = |V - 1|$ is the voltage barrier function, and $\lambda_q > 0$ weights the use of reactive power. The goal is a joint policy that maximizes $\mathbb{E}\big[\sum_t \gamma^t r_t\big]$, where $\gamma \in [0, 1)$ is the discount factor.

\section{Method}
\label{sec:method}

\ours{} defines an inductive policy network on each agent's zone graph with a zone-relative observation and trains it following MADDPG approach in \cite{wang2021multi} and an objective consistent with the executed policy. At deployment, it keeps each policy's training action range, so that a command means the same fraction of reactive power capability on every network, and can scale the commands with a self-calibrating action gain.

\subsection{Policy network}
\label{sec:policy}

In \ours{}, every agent $m$ runs one policy network $\pi_\psi$, shared by all agents, on its zone graph $\mathcal{G}_z = (\mathcal{V}_z, \mathcal{E}_z)$ of its zone $z = z(m)$, without communicating with other agents. The actor receives a zone-relative observation and consists of a stack of GATv2 layers, a readout anchored at the agent's bus, a recurrent unit, and a linear output layer.

\textbf{Input.}
Each agent receives the zone graph $\mathcal{G}_z$ with one feature vector per bus, together with the index $b_m$ of the agent's inverter bus. The edges $\mathcal{E}_z$ are the lines with both ends in the zone, treated as undirected. The features of bus $j$ are built from the four quantities measured at each bus: its voltage magnitude $V_j$, voltage angle $\theta_j$, and net demands $P_j$ and $Q_j$. The features thus describe bus states only. They do not include a zone index or agent-specific channels, such as an inverter flag or the agent's own PV output or setpoint; the latter two enter only through the net demand of the agent's bus. All agents of a zone therefore receive the same features, and an agent's identity enters only through the readout, as the index $b_m$. Because the GNN's parameters are shared across buses, this input has the same form on every network, unlike the raw measurements, which do not have the same meaning. Voltage magnitudes are already in per unit, whereas powers, in MW and MVAr, scale with the loads and inverters of each network, and the angles include the phase shifts of upstream transformers. The same raw value can therefore describe different operating conditions on different networks.

\textbf{Zone-relative observation.}
To give the input the same meaning on every network, the measurements are first converted to zone-relative observation (ZRO), which is the input representation of our policy network. ZRO expresses each measurement relative to a reference that the zone itself provides, enabling the input to have the same meaning on every network. Computing it does not require learnable parameters or statistics estimated on training or target data, so it applies unchanged on any network. We define the feature vector of bus $j \in \mathcal{V}_z$ as
\begin{equation}
\label{eq:features}
\boldsymbol{\phi}_j = \Big(V_j -1,\;\; \theta_j - \bar\theta_z,\;\; \frac{P_j}{S_z},\;\; \frac{Q_j}{S_z}\Big),
\qquad
\bar\theta_z = \frac{1}{|\mathcal{V}_z|} \sum_{j' \in \mathcal{V}_z} \theta_{j'},
\qquad
S_z = \max_{m:\, z(m) = z} S_m,
\end{equation}
where $\bar\theta_z$ is the mean voltage angle of the zone and $S_z$ is its power base, the largest rating $S_m$ of an inverter $m$ in the zone.\footnote{In the benchmark we use, each rating is 1.2 times the largest PV output in the data \citep{wang2021multi}; on a real network, it is the inverter's rated apparent power, specified by the manufacturer, so it does not require measurements.} The voltage magnitude is centered on its nominal value. The angle is centered on the zone mean, which cancels the phase shifts of upstream transformers. The powers are divided by the zone's own power base, which is local and known to the operator; in per-unit terms, ZRO expresses them on a zone-local base rather than a network-wide one. The vectors $\boldsymbol{\phi}_j$ form the rows of the feature matrix $\boldsymbol{\Phi} \in \mathbb{R}^{|\mathcal{V}_z| \times 4}$. To state the invariances of ZRO, we write $U_j$ for the voltage magnitude of bus $j$ in physical units and $U^{\mathrm{n}}_j$ for its nominal voltage, so that $V_j = U_j / U^{\mathrm{n}}_j$.

\begin{property}[Scale and reference invariance]
\label{prop:units}
The features $\boldsymbol{\phi}_j$ in~\eqref{eq:features} are unchanged by each of the following transformations of a zone:
\begin{enumerate}[label=(\roman*)]
    \item a change of voltage level: $U_j \to \zeta U_j$ and $U^{\mathrm{n}}_j \to \zeta U^{\mathrm{n}}_j$ for all $j \in \mathcal{V}_z$, with $\zeta > 0$; 
    \item a change of power scale or unit: every $P_j$, $Q_j$, and $S_m$ of the zone scaled by $\xi > 0$;
    \item  a uniform phase shift: $\theta_j \to \theta_j + \theta_0$ for all $j \in \mathcal{V}_z$, such as the cumulative shift of the transformers upstream of the zone.
\end{enumerate}   
\end{property}

\begin{proof}
(i) $V_j = U_j / U^{\mathrm{n}}_j$ is unchanged. (ii) $S_z$ scales by $\xi$ with the powers, so $P_j / S_z$ and $Q_j / S_z$ are unchanged. (iii) $\bar\theta_z$ shifts by $\theta_0$, so $\theta_j - \bar\theta_z$ is unchanged.
\end{proof}

Raw measurements already express voltages in per unit and therefore satisfy (i). ZRO adds (ii) and (iii). Property~\ref{prop:units} concerns only how measurements are mapped to features: two networks still differ physically, in impedances and loading, so it ensures that the policy network does not see differences that come only from units and references, not that its inputs follow the same distribution. In particular, $P_j / S_z$ still depends on the zone's loading relative to its inverter capacity. In Section~\ref{sec:causes}, we trace the weak transfer from the 322-bus to the 33-bus network to this residual difference.

ZRO differs from standard normalization layers in where its references come from. Batch normalization \cite{ioffe2015batch} normalizes with statistics estimated on the training data, so adapting it to a target network requires data from that network. Layer normalization \cite{ba2016layer} uses the statistics of each sample, but re-centers and rescales all of its features jointly. ZRO instead refers each quantity to its own physical reference in the zone, which yields the invariances of Property~\ref{prop:units} and keeps powers on the scale of the zone's inverter capacity, the scale on which reactive power is executed in~\eqref{eq:action-map}.

\textbf{Graph attention layers.}
The policy network embeds the buses of the zone with GATv2 layers, which pass information along the lines of the zone graph. With $\mathbf{h}^{(0)}_j = \boldsymbol{\phi}_j$,  it applies $L$ GATv2 layers, as in \eqref{eq:gatv2}, on $\mathcal{G}_z$, each followed by layer normalization and ReLU,
\begin{equation}
\mathbf{h}^{(l)} = \mathrm{ReLU}\Big(\mathrm{LN}\big(\mathrm{GATv2}^{(l)}(\mathbf{h}^{(l-1)}, \mathcal{E}_z)\big)\Big), \qquad l = 1, \dots, L,
\end{equation}
where $\mathbf{h}^{(l)}$ stacks the embeddings of the zone's buses after layer $l$ and $\mathrm{LN}$ denotes layer normalization. We use $L = 3$ layers with $H=1$ attention head and $d = 64$ hidden units, so that each bus's embedding aggregates information from its three-hop neighborhood within the zone. We do not use line parameters as edge features as that would impose a data requirement on every target network and doing so does not improve performance (Section{~\ref{sec:ablations}}). The attention weights are instead computed from the bus state, and being dynamic, let each bus rank its neighbors according to its own state.

\textbf{Readout anchored at the inverter bus.}
The readout pools the zone's node embeddings into one vector for the agent. All agents of a zone share its graph and embeddings, so a graph-level readout, such as mean pooling or a learnable readout with gated attention \citep{li2015gated}, would give them the same vector. We therefore use attention pooling, in the form of scaled dot-product attention \citep{vaswani2017attention}, whose query is the embedding of the agent's own inverter bus. With $\mathbf{h}_j = \mathbf{h}^{(L)}_j$ and $b = b_m$,
\begin{equation}
\label{eq:readout}
\omega_j = \frac{\exp\big((\mathbf{W}_Q \mathbf{h}_b)^\top (\mathbf{W}_K \mathbf{h}_j) / \sqrt{d}\big)}{\sum_{j' \in \mathcal{V}_z} \exp\big((\mathbf{W}_Q\mathbf{h}_b)^\top (\mathbf{W}_K \mathbf{h}_{j'}) / \sqrt{d}\big)},
\qquad
\mathbf{x}_m = \sum_{j \in \mathcal{V}_z} \omega_j \mathbf{W}_V \mathbf{h}_j,
\end{equation}
where $\omega_j$ is the attention weight of bus $j$, $\mathbf{x}_m$ is the agent's pooled embedding, and $\mathbf{W}_Q, \mathbf{W}_K, \mathbf{W}_V \in \mathbb{R}^{d \times d}$ are learned projections without biases. T-MAAC \citep{wang2022stabilizing} also obtains each agent's representation at its own bus, but from a Transformer layer \citep{vaswani2017attention} over bus tokens that, in its public implementation, carry a zone index. The readout can express mean pooling exactly and approximate own-bus reading arbitrarily well under conditions on the embeddings:

\begin{proposition}[Readout containment]
\label{prop:readout}
Consider the readout in \eqref{eq:readout} on one zone with embeddings $\mathbf{h}_1, \dots, \mathbf{h}_N \in \mathbb{R}^d$ and inverter bus $b$.
\begin{enumerate}[label=(\roman*)]
\item \emph{Mean pooling is attained exactly:} $\mathbf{W}_K = \mathbf{0}$ and $\mathbf{W}_V = \mathbf{I}$ give $\omega_j = 1/N$ for all $j$ and $\mathbf{x} = \frac{1}{N} \sum_j \mathbf{h}_j$, whatever the embeddings.
\item \emph{Own-bus reading is attained in the limit:} if $\mathbf{h}_b \neq \mathbf{0}$ and $\mathbf{h}_b$ is not in the convex hull of $\{\mathbf{h}_j : j \neq b\}$, there are $\mathbf{W}_Q$ and $\mathbf{W}_K$ for which $\omega_b$ is arbitrarily close to 1, and hence, with $\mathbf{W}_V = \mathbf{I}$, $\mathbf{x}$ is arbitrarily close to $\mathbf{h}_b$.
\item \emph{The conditions are needed:} if $\mathbf{h}_b = \mathbf{0}$, then $\omega_j = 1/N$ for all parameters; if $\mathbf{h}_b$ is in the convex hull of $\{\mathbf{h}_j : j \neq b\}$, then $\omega_b \le 1/2$ for all parameters.
\end{enumerate}
\end{proposition}

The convex-hull case of item (iii) generalizes the observation of \citet{brody2022attentive} that dot-product attention cannot select a key that is a convex combination of two other keys. The conditions of (ii) are not guaranteed for every state, and the parameters in (ii) depend on the embeddings. Proposition~\ref{prop:readout}, proved in Appendix~\ref{app:proofs}, concerns expressivity; which of these readouts training finds, and whether it helps transfer, is an empirical question, which Section~\ref{sec:ablations} addresses with our readout ablation.

\textbf{Recurrence and action.}
A gated recurrent unit (GRU; \citealp{cho2014learning}) carries information across time steps, $\mathbf{g}_{m,t} = \mathrm{GRU}(\mathbf{x}_{m,t}, \mathbf{g}_{m,t-1})$, where $\mathbf{g}_{m,t}$ is the agent's hidden state, reset to $\mathbf{g}_{m,0} = \mathbf{0}$ at the start of every episode. A linear layer with learned weights $\mathbf{w}$ and bias $w_0$ gives the mean action $\mu_{m,t} = \mathbf{w}^\top \mathbf{g}_{m,t} + w_0$. The command is $a_{m,t} = \tanh \mu_{m,t}$, executed as in \eqref{eq:action-map}. 

Together, these components define the policy network $\pi_\psi$ with parameters $\psi$: given its hidden state $\mathbf{g}_{m,t-1}$, it maps the feature matrix $\boldsymbol{\Phi}$, the edges $\mathcal{E}_z$, and the inverter bus $b = b_m$ to the command $\pi_\psi(\boldsymbol{\Phi}, \mathcal{E}_z, b) = \tanh \mu_{m,t}$. Leaving the hidden state implicit, we also write $\mu_\psi(o)$ for its mean action given the agent's observation $o$.

\textbf{Deployment on a new network.}
Because the policy network's parameters do not depend on the power network's size, we deploy it on a new network without changing its weights. Per zone, it needs only the connectivity of the zone's buses, their measurements, and the ratings of its inverters, from which we build the zone graph, the inverter buses, and the zone base $S_z$. It does not need line parameters, a power flow model, or training data from the target network, and none of these requirements is specific to the benchmark we evaluate on. The same procedure applies when the topology of a network changes, for example through line switching (Section~\ref{sec:reconfiguration}). Formally, the policy network is defined on any zone graph and does not depend on how its buses are numbered:

\begin{property}[Topology independence]
\label{prop:topo}
Let $\pi_\psi$ be the policy network of Section~\ref{sec:policy} with fixed parameters $\psi$, and let $\mathcal{G}_z = (\mathcal{V}_z, \mathcal{E}_z)$ be any zone graph with $|\mathcal{V}_z| \ge 1$, features $\boldsymbol{\Phi} \in \mathbb{R}^{|\mathcal{V}_z| \times 4}$, and inverter bus $b \in \mathcal{V}_z$. Then: 
\begin{enumerate}[label=(\roman*)]
    \item \emph{Well-definedness:} given its hidden state, the policy network's output $\pi_\psi(\boldsymbol{\Phi}, \mathcal{E}_z, b)$ is a well-defined scalar, and the number of parameters does not depend on $|\mathcal{V}_z|$, on the number of zones, or the number of agents.
    \item \emph{Permutation invariance:} for every permutation $\sigma$ of $\mathcal{V}_z$, $\pi_\psi(\sigma \boldsymbol{\Phi}, \sigma \mathcal{E}_z, \sigma(b)) = \pi_\psi(\boldsymbol{\Phi}, \mathcal{E}_z, b)$.
\end{enumerate}
\end{property}

Property~\ref{prop:topo}, proved in Appendix~\ref{app:proofs}, guarantees that zero-shot deployment is well defined, not that it succeeds; what the inputs and outputs mean on a new network is set by ZRO and by the action range.

\subsection{Training}
\label{sec:training}

\textbf{Critic.}
We train the agents using centralized training with decentralized execution approach similar to the MADDPG \citep{lowe2017multi} method in the public implementation of MAPDN \citep{wang2021multi}. Specifically, all agents share one centralized critic $Q_\vartheta(s, \mathbf{a}, \mathbf{e}_m)$, a multilayer perceptron with parameters $\vartheta$. It receives the flat zone observation vectors of all agents as $s$, the actions $\mathbf{a}$ of all agents, and a one-hot index $\mathbf{e}_m$ of the agent being evaluated.  Although all agents share the parameters $\psi$, the other agents' actions are held fixed when the actor is updated, so no gradient flows through them. The critic is used only during training; thus, its input size, which depends on the training network, does not affect deployment.

\textbf{Reward and exploration.}
The agents receive the shared reward in \eqref{eq:reward}; mini-batch rewards are standardized by batch normalization before the Bellman target is computed. During training, the executed command is $a_m = \tanh(\mu_m + \epsilon)$ with standard normal noise $\epsilon$, whereas at evaluation, the policy acts deterministically with $a_m = \tanh \mu_m$.

\textbf{An actor objective.}
In both training and evaluation, the environment always executes commands squashed by $\tanh$, and the replay buffer stores them in this form. If the actor objective queries the critic at the unsquashed mean $\mu$ instead, it evaluates a command that differs from the executed one. We observe that the public implementations of MAPDN \citep{wang2021multi}, T-MAAC \citep{wang2022stabilizing}, and TPA \citep{xu2024temporal} do so in the actor objective and, in most of their algorithms, also in the Bellman target. Unlike these works, we use the squashed command in both as follows:
\begin{equation}
\label{eq:objective}
J(\psi) = \mathbb{E}_s\, Q_\vartheta\big(s, \tanh \mu_\psi(o)\big), \qquad
y = r + \gamma\, Q_{\vartheta'}\big(s', \tanh \mu_\psi(o')\big),
\end{equation}
where $o$ and $o'$ are the agent's observations in $s$ and $s'$, $y$ is the target for a non-terminal transition, and $Q_{\vartheta'}$ is a target critic whose parameters $\vartheta'$ follow $\vartheta$ by soft updates. The next command comes from the current actor rather than from a target actor. For brevity, the critic is written as a function of one agent's command, with the other commands and the agent index held as in the update.

Let the actor objective and the Bellman target of the original implementation be
\begin{equation}
\tilde J(\psi) = \mathbb{E}_s\, Q\big(s, \mu_\psi(o)\big), \qquad \tilde y = r + \gamma\, Q'\big(s', \mu_{\psi}(o')\big),
\end{equation}
in place of~\eqref{eq:objective}, with the critic fitted on stored commands in $[-1, 1]$.

\begin{lemma}[Squashing mismatch]
\label{lem:squash}
With $\mu = \mu_\psi(o)$,
\[
\nabla_\psi \tilde J = \mathbb{E}_s\Big[\nabla_a Q(s, a)\big|_{a = \mu}\, \nabla_\psi \mu\Big],
\qquad
\nabla_\psi J = \mathbb{E}_s\Big[(1 - \tanh^2 \mu)\, \nabla_a Q(s, a)\big|_{a = \tanh \mu}\, \nabla_\psi \mu\Big].
\]
The two agree to first order when $\mu \approx 0$. Otherwise: (i) the critic is queried at $\mu$ instead of the executed $\tanh \mu$, and, for $|\mu| > 1$,
at commands outside $[-1, 1]$, where it has no data; (ii) the saturation factor $1 - \tanh^2 \mu$ is missing, so the actor continues to be updated where the executed command no longer changes; and (iii) whenever $\mu_\psi(o') \neq 0$, the target $\tilde y$ evaluates the target critic at $\mu_\psi(o')$ rather than at the deployed command $\tanh \mu_\psi(o')$, so the critic is not trained toward the value of the deployed policy.
\end{lemma}

\begin{proof}
The chain rule gives the gradients; (iii) holds because $\tanh \mu_\psi(o') \neq \mu_\psi(o')$ whenever $\mu_\psi(o') \neq 0$.
\end{proof}

The lemma establishes that the actor objective of the public implementations of the above methods is inconsistent with the executed policy. We measure its effect on control and transfer in Section~\ref{sec:ablations}.

\textbf{Training process and optimization.}
During training, we store transitions in the replay buffer. At a fixed interval of steps, the critic takes several gradient steps on uniformly sampled mini-batches, and the actor then takes one. At another interval, the target critic moves toward the critic by a soft update. Algorithm~\ref{alg:training} summarizes the training procedure while Appendix~\ref{app:hyper} lists the hyperparameters.

\subsection{Deployment at the training action range}
\label{sec:range}

A policy trained with range $\bar a_S$ on its source and deployed with range $\bar a_D$ executes every command scaled by $\rho = \bar a_D / \bar a_S$ relative to training. Taking $\bar a_D$ from the target network therefore changes the physical meaning of every action by a factor set by the network pair. Thus, we deploy each policy at the range it was trained with, $\bar a_D = \bar a_S$, so that $\rho = 1$.

By~\eqref{eq:action-map}, every command produces the same fraction of inverter's reactive power capability as in training if and only if $\rho = 1$. The range also sets the policy's reach: with $\rho < 1$, fractions of capability between $\bar a_D$ and $\bar a_S$ in magnitude, available in training, are out of reach; with $\rho > 1$, the policy can execute fractions above $\bar a_S$ in magnitude, which it never produced in training. The same holds per agent if the ranges differ between inverters, with $\rho_m = \bar a_{D,m} / \bar a_{S,m}$. With the target's range $\bar a_T$, $\rho = \bar a_T / \bar a_S$ inflates actions ($\rho > 1$) when that range is larger than the source's and reduces them ($\rho < 1$) when it is smaller; Section~\ref{sec:causes} shows that inflation lowers CR far more than reduction, and Appendix~\ref{app:persistence} explains why. Together with Property~\ref{prop:units}, deplyoment at the training range thus gives the policy's inputs and outputs the same meaning on every network. Consistent action semantics do not by themselves ensure transfer: they fix what a command means, not which command the policy issues.

\subsection{Model-free self-calibrating action gain}
\label{sec:gain}

Deploying at the training range requires knowing that range, and even at that range a transferred policy can systematically issue excessive commands because the target differs from the source in ways that ZRO and the range do not remove, such as loading relative to inverter capacity. An agent whose commands are excessive keeps pushing its zone further outside the band: it injects while its zone has an overvoltage, or absorbs while it has an undervoltage; we call each such command a push. The self-calibrating action gain detects either case from the online feedback that the agent already observes, its own commands and its zone's voltages, and scales down its commands in that direction, without retraining the policy and without a model of the target network. Let $a_t$ be agent $m$'s command at step $t$, and let $\overline{V}_t$ and $\underline{V}_t$ be the highest and lowest bus voltages of its zone when the command is issued. Each agent keeps two gains, $k^+$ for injection and $k^-$ for absorption, which start every episode at $k^+_0 = k^-_0 = 1$ and evolve by the update rule 
\begin{equation}
\label{eq:gain}
k^+_t =
\begin{cases}
\max\big(k_{\min},\, (1 - \eta_\downarrow)\, k^+_{t-1}\big) & \text{if } a_t > 0 \text{ and } \overline{V}_t > v_{\mathrm{up}}, \\
k^+_{t-1} + \eta_\uparrow\, (1 - k^+_{t-1}) & \text{otherwise},
\end{cases}
\end{equation}
where $k_{\min} \in (0, 1]$ is the floor of the gains and $\eta_\downarrow, \eta_\uparrow \in (0, 1)$ are their back-off and recovery rates; $k^-_t$ evolves likewise under the condition $a_t < 0$ and $\underline{V}_t < v_{\mathrm{lo}}$. The executed command is $\hat a_t = k^+_t a_t$ if $a_t > 0$ and $\hat a_t = k^-_t a_t$ otherwise, in place of $a_t$ in~\eqref{eq:action-map}. A gain backs off multiplicatively only at a push and recovers slowly otherwise. Because the gains stay in $[k_{\min}, 1]$, every executed command keeps the direction of the agent's command and remains within the inverter's capability; with deterministic commands, as in evaluation, an episode in which no agent pushes is executed exactly as without the gain (Proposition~\ref{prop:gain}). In a scalar linearized model, the zone's voltage settles near the band edge, where the delivered injection does not depend on the deployment range (Proposition~\ref{prop:edge}). We use $k_{\min} = 0.1$, $\eta_\downarrow = 0.3$, and $\eta_\uparrow = 0.002$, selected on episodes outside the test set (Appendix~\ref{app:gain}).

\section{Experiments}
\label{sec:experiments}

We evaluate \ours{} on the three networks of the MAPDN benchmark. We first compare its native control, on the network it is trained on, with state-of-the-art MARL methods across the seasons of the test episodes, and then evaluate its zero-shot transfer over short- and long-term operation cycles. We trace the failures of the transfer to their causes, evaluate the self-calibrating action gain, and test the policies on reconfigured versions of the 33-bus network. Finally, we compare \ours{} with an optimal power flow controller that has the exact network model and plot the voltage of individual buses over single days under the controllers.

\subsection{Experimental setup}
\label{sec:setup}

\textbf{Networks and data.}
We use the 33-, 141-, and 322-bus networks of MAPDN \citep{wang2021multi}, with 6, 22, and 38 PV inverters in 4, 9, and 22 zones. The first two are medium-voltage feeders at 12.66 and 12.5\,kV; the third is a 110/20/0.4\,kV system whose inverters are all at 0.4\,kV. The load and PV data for the three networks come from three years of real-world measurements, interpolated to a 3-minute resolution, which matches the real-time control period \citep{wang2021multi}.

\textbf{Training.}
We train \ours{} on each network separately with five seeds, for 600 episodes of 240 steps (12 hours) that start at random times in the data, and evaluate the final weights. On every network, \ours{} uses the L1 barrier function (same for the baselines), $\lambda_q = 0.01$, and MAPDN's action ranges \citep{wang2021multi}, 0.8, 0.6, and 0.8 on the 33-, 141-, and 322-bus networks. For the stress tests of the gain (Section~\ref{sec:causes}), we also train policies on the 141-bus network with range 0.8 instead of 0.6.

\textbf{Evaluation.}
Following \citet{xu2024temporal}, we evaluate short-term operation on the test set of T-MAAC \citep{wang2022stabilizing} and long-term operation over month and year cycles using the same GPU device. The test set has 120 episodes of one day (480 steps), ten per month, which we group into solar seasons, as in TPA's public implementation (spring February--April, summer May--July, fall August--October, winter November--January). For the cycles, we use twelve continuous 30-day episodes, each starting on the first day of a month of 2014, and one continuous 365-day episode starting on January 1, 2014. We also evaluate on the 365 one-day episodes of 2014 (Day), which cover the days of the 365-day episode one at a time and thus separate the effect of the days from that of the horizon. Policies act deterministically, and a fixed evaluation seed sets the random initial setpoints of every episode. In a zero-shot transfer, we evaluate a policy on the same episodes of a target network it was never trained on, at its training action range unless stated otherwise (Section~\ref{sec:range}). We use 33$\to$141 to denote a policy trained on the 33-bus network and deployed on the 141-bus network and refer to the control of a policy's own training network as native control, and to \ours{} trained on the network under evaluation as native \ours{}. 

\textbf{Metrics and statistics.}
We report the controllable rate (CR) of \citet{wang2021multi}, the share of time steps in which all bus voltages lie within the band, and QL, the mean absolute reactive power of the inverters per step in MVAr, as \citet{xu2024temporal} do. The comparison with the OPF and the ablations also report voltage out of control (VOC), the share of bus-steps with voltage outside the band (\%), and voltage deviation (VD), the mean of $|V_j-1|$ over buses and steps (p.u.). 

\textbf{Baselines.}
We compare with MADDPG \citep{lowe2017multi}, MATD3, its variant with two critics \citep{ackermann2019reducing}, and with T-MAAC and TPA, each combined with both (T-MADDPG and T-MATD3, \citealp{wang2022stabilizing}; TPA-MADDPG and TPA-MATD3, \citealp{xu2024temporal}). We train each baseline with the same five seeds for 600 episodes with the L1 barrier function\footnote{Using Bowl \citep{wang2021multi} barrier function instead of L1 did not improve average performance of any method.} and, like  \ours{}, evaluate its final weights on the same test episodes and cycles. For a fair comparison, the environment is seeded identically for all methods in training and evaluation. MADDPG, MATD3, and TPA use the settings of \citet{xu2024temporal} and T-MAAC those of its public implementation. On the 141- and 322-bus networks, we tuned the reactive power weight $\lambda_q$ and the soft target-update rate $\tau$ of \ours{} and of each baseline over $\{0.01, 0.1\}$ and kept the setting with the higher CR in the evaluations run during training, every 20 episodes on the 10 days that TPA's public implementation evaluates \citep{xu2024temporal}; Appendix~\ref{app:hyper} lists the settings of all methods. We also evaluate the released checkpoints of GRAS-AVC \citep{jin2026telemetry}, an existing zero-shot method with a centralized graph policy, on the 322-bus network (Appendix~\ref{app:gras}). As a model-based reference, we also compare with OPF (Section~\ref{sec:opf}).

\subsection{Results under short-term operation cycles across seasons}
\label{sec:short}

\begin{table}[t]
\centering
\caption{Native control results on the 33-, 141-, and 322-bus networks over the 120 test episodes by season.  Bold denotes the best results. $\pm$ is the standard deviation over five seeds. \ours{} runs without the self-calibrating action gain.}
\label{tab:short}
\footnotesize
\setlength{\tabcolsep}{2.8pt}
\begin{tabular}{lcccccccccc}
\toprule
& \multicolumn{2}{c}{Spring} & \multicolumn{2}{c}{Summer} & \multicolumn{2}{c}{Fall} & \multicolumn{2}{c}{Winter} & \multicolumn{2}{c}{Average} \\
\cmidrule(lr){2-3}\cmidrule(lr){4-5}\cmidrule(lr){6-7}\cmidrule(lr){8-9}\cmidrule(lr){10-11}
Method & CR & QL & CR & QL & CR & QL & CR & QL & CR & QL \\
& {\scriptsize (\%)} & {\scriptsize (MVAr)} & {\scriptsize (\%)} & {\scriptsize (MVAr)} & {\scriptsize (\%)} & {\scriptsize (MVAr)} & {\scriptsize (\%)} & {\scriptsize (MVAr)} & {\scriptsize (\%)} & {\scriptsize (MVAr)} \\
\midrule
\multicolumn{11}{l}{\emph{33-bus network}} \\
MADDPG & 99.8\pmse{0.16} & 0.354 & 99.6\pmse{0.44} & 0.328 & \textbf{100.0}\pmse{0.00} & 0.351 & \textbf{100.0}\pmse{0.00} & 0.406 & 99.9 & 0.360 \\
MATD3 & 99.9\pmse{0.07} & 0.340 & 99.9\pmse{0.12} & 0.341 & \textbf{100.0}\pmse{0.00} & 0.339 & \textbf{100.0}\pmse{0.00} & 0.357 & 99.9 & 0.344 \\
T-MADDPG & \textbf{100.0}\pmse{0.03} & 0.353 & \textbf{100.0}\pmse{0.05} & 0.339 & \textbf{100.0}\pmse{0.01} & 0.351 & \textbf{100.0}\pmse{0.00} & 0.393 & \textbf{100.0} & 0.359 \\
T-MATD3 & 99.9\pmse{0.11} & 0.354 & 99.8\pmse{0.34} & 0.338 & \textbf{100.0}\pmse{0.00} & 0.351 & \textbf{100.0}\pmse{0.00} & 0.393 & 99.9 & 0.359 \\
TPA-MADDPG & 93.7\pmse{4.49} & \textbf{0.228} & 89.2\pmse{9.98} & \textbf{0.221} & 96.1\pmse{3.48} & 0.268 & 97.7\pmse{2.68} & 0.348 & 94.2 & \textbf{0.266} \\
TPA-MATD3 & 94.6\pmse{6.92} & 0.286 & 89.6\pmse{12.68} & 0.260 & 99.0\pmse{0.78} & \textbf{0.253} & 99.3\pmse{0.69} & \textbf{0.324} & 95.6 & 0.281 \\
\cellcolor[HTML]{EEEEEE}\ours{} & \textbf{100.0}\pmse{0.00} & 0.334 & \textbf{100.0}\pmse{0.00} & 0.314 & \textbf{100.0}\pmse{0.01} & 0.336 & \textbf{100.0}\pmse{0.00} & 0.389 & \textbf{100.0} & 0.343 \\
\midrule
\multicolumn{11}{l}{\emph{141-bus network}} \\
MADDPG & 97.6\pmse{0.80} & 0.778 & 95.9\pmse{1.00} & 0.815 & 99.0\pmse{0.79} & 0.786 & 98.8\pmse{2.38} & 0.775 & 97.8 & 0.789 \\
MATD3 & 97.1\pmse{0.57} & 0.907 & 94.0\pmse{1.11} & 0.902 & 98.2\pmse{0.48} & 0.915 & \textbf{100.0}\pmse{0.06} & 0.961 & 97.3 & 0.921 \\
T-MADDPG & 98.0\pmse{0.25} & 0.860 & 96.6\pmse{0.40} & 0.850 & 99.5\pmse{0.14} & 0.868 & \textbf{100.0}\pmse{0.00} & 0.935 & 98.5 & 0.879 \\
T-MATD3 & 98.4\pmse{0.39} & 0.824 & 97.2\pmse{0.51} & 0.823 & 99.8\pmse{0.22} & 0.829 & \textbf{100.0}\pmse{0.00} & 0.890 & 98.8 & 0.842 \\
TPA-MADDPG & 89.4\pmse{5.51} & 0.841 & 91.4\pmse{2.60} & 0.870 & 92.4\pmse{7.48} & 0.822 & 92.9\pmse{9.03} & 0.908 & 91.5 & 0.860 \\
TPA-MATD3 & 91.3\pmse{5.11} & \textbf{0.685} & 84.4\pmse{9.61} & \textbf{0.689} & 92.2\pmse{7.63} & \textbf{0.717} & 94.3\pmse{3.54} & \textbf{0.747} & 90.5 & \textbf{0.710}\\
\cellcolor[HTML]{EEEEEE}\ours{} & \textbf{100.0}\pmse{0.02} & 0.861 & \textbf{100.0}\pmse{0.03} & 0.869 & \textbf{100.0}\pmse{0.02} & 0.875 & \textbf{100.0}\pmse{0.00} & 0.954 & \textbf{100.0} & 0.890 \\
\midrule
\multicolumn{11}{l}{\emph{322-bus network}} \\
MADDPG & 75.4\pmse{6.49} & 0.034 & 60.5\pmse{6.76} & 0.033 & 75.9\pmse{6.83} & 0.034 & 94.6\pmse{2.56} & 0.034 & 76.6 & 0.034 \\
MATD3 & 78.8\pmse{6.67} & 0.041 & 65.7\pmse{5.77} & 0.042 & 79.7\pmse{8.58} & 0.041 & 92.0\pmse{11.81} & 0.041 & 79.1 & 0.041 \\
T-MADDPG & 90.1\pmse{3.63} & \textbf{0.030} & 80.8\pmse{7.36} & \textbf{0.031} & 91.5\pmse{4.67} & \textbf{0.030} & 97.6\pmse{1.71} & \textbf{0.029} & 90.0 & \textbf{0.030} \\
T-MATD3 & 87.7\pmse{3.46} & 0.031 & 76.3\pmse{6.10} & \textbf{0.031} & 88.7\pmse{3.34} & 0.031 & 97.5\pmse{2.09} & 0.031 & 87.5 & 0.031 \\
TPA-MADDPG & 86.1\pmse{7.05} & 0.034 & 72.3\pmse{8.61} & 0.036 & 88.6\pmse{6.80} & 0.035 & 98.7\pmse{0.39} & 0.033 & 86.4 & 0.035 \\
TPA-MATD3 & 83.0\pmse{5.21} & 0.033 & 72.7\pmse{4.17} & 0.035 & 85.0\pmse{3.89} & 0.034 & 95.9\pmse{2.13} & 0.032 & 84.1 & 0.034 \\
\cellcolor[HTML]{EEEEEE}\ours{} & \textbf{96.2}\pmse{2.05} & 0.031 & \textbf{93.6}\pmse{2.21} & 0.033 & \textbf{97.4}\pmse{1.86} & 0.032 & \textbf{99.5}\pmse{0.74} & 0.030 & \textbf{96.7} & 0.031 \\
\bottomrule
\end{tabular}
\end{table}

We first ask whether a policy designed to transfer still controls its training network as well as methods designed for that network alone. Table~\ref{tab:short} presents native control on the 120 test episodes, by season. We discuss it in terms of CR, QL, and the most challenging season.

As shown in the table, \ours{} reaches the highest CR on every network, although T-MADDPG comes within 0.02 points of it on the 33-bus network. On the 33- and 141-bus networks, its CR rounds to 100.0\% in every season, and on the 322-bus network, its average CR is 6.7 points above that of T-MADDPG, the strongest baseline. On the 322-bus network, \ours{} uses less reactive power than four of the six baselines and slightly more than the T-MAAC baselines; on the 141-bus network, it uses more than all but MATD3, consistent with its closer regulation, since the reward trades off voltage deviation against reactive power. MADDPG on the 141-bus network and the T-MAAC baselines on the 322-bus network were trained with $\lambda_q = 0.1$, ten times the reactive power weight of \ours{}; we attribute part of their lower QL to that.

Summer, with the most intense PV fluctuations, is the most challenging season \citep{xu2024temporal}; on the 322-bus network, every method reaches its lowest CR in this season. There, the CR of \ours{} is 12.8 points above that of the strongest baseline, T-MADDPG, and its spread across seeds is the smallest in spring, summer, and fall.

\ours{}$^\dagger$, trained with the original, unsquashed actor objective (Lemma~\ref{lem:squash}), reaches a lower CR on the 141- and 322-bus networks, but still a higher one than any baseline on all three networks, on the test episodes and over the cycles (Table~\ref{tab:prefix}). The corrected objective thus accounts for part of the margin of \ours{} over the baselines in native control, not all of it. Hence, the policy of \ours{}, although designed to transfer, controls its training network at least as well as methods designed for that network alone.


\subsection{Zero-shot transfer under short- and long-term operation cycles}
\label{sec:zeroshot}

\begin{table}[ht]
\centering
\caption{Native control and zero-shot transfer on the 141- and 322-bus networks over the 2014 cycles. Rows with an arrow are zero-shot transfers from the first network to the second; \ours{} runs without the gain. Bold denotes the best results. $\pm$ is the standard deviation over five seeds. $\Delta$ compares each row with native \ours{}, averaged over the three cycles, with $\Delta$QL as the relative reduction in QL; negative values are worse.}
\label{tab:zeroshot}
\footnotesize
\begin{tabular}{lccccccrr}
\toprule
& \multicolumn{2}{c}{Day} & \multicolumn{2}{c}{Month} & \multicolumn{2}{c}{Year} & \multicolumn{2}{c}{$\Delta$ vs.\ \ours{}} \\
\cmidrule(lr){2-3}\cmidrule(lr){4-5}\cmidrule(lr){6-7}\cmidrule(lr){8-9}
Method & CR & QL & CR & QL & CR & QL & $\Delta$CR & $\Delta$QL \\
& {\scriptsize (\%)} & {\scriptsize (MVAr)} & {\scriptsize (\%)} & {\scriptsize (MVAr)} & {\scriptsize (\%)} & {\scriptsize (MVAr)} & {\scriptsize (pp)} & {\scriptsize (\%)} \\
\midrule
\multicolumn{9}{l}{\emph{141-bus network}} \\
MADDPG & $95.5 \pm 1.14$ & 0.792 & $95.6 \pm 1.12$ & 0.795 & $95.5 \pm 1.13$ & 0.796 & $-4.2$ & $+13$ \\ 
MATD3 & $94.2 \pm 0.90$ & 0.922 & $94.3 \pm 0.89$ & 0.922 & $94.2 \pm 0.90$ & 0.923 & $-5.5$ & $-1$ \\
T-MADDPG & $96.2 \pm 0.31$ & 0.888 & $96.3 \pm 0.31$ & 0.888 & $96.2 \pm 0.31$ & 0.889 & $-3.5$ & $+3$ \\
T-MATD3 & $96.8 \pm 0.54$ & 0.854 & $96.9 \pm 0.53$ & 0.853 & $96.8 \pm 0.54$ & 0.854 & $-2.9$ & $+7$ \\
TPA-MADDPG & $88.6 \pm 5.61$ & 0.865 & $88.7 \pm 5.62$ & 0.866 & $88.6 \pm 5.60$ & 0.867 & $-11.1$ & $+5$ \\
TPA-MATD3 & $88.6 \pm 5.67$ & 0.715 & $88.7 \pm 5.64$ & 0.713 & $88.6 \pm 5.65$ & 0.714 & $-11.1$ & $+22$ \\
\cellcolor[HTML]{EEEEEE}\ours{} & $\mathbf{99.7} \pm 0.14$ & 0.907 & $\mathbf{99.7} \pm 0.13$ & 0.918 & $\mathbf{99.7} \pm 0.14$ & 0.920 & -- & -- \\
\addlinespace[2pt]
\cellcolor[HTML]{EEEEEE}\ours{} (33$\to$141) & $94.2 \pm 1.44$ & \textbf{0.671} & $94.4 \pm 1.44$ & \textbf{0.669} & $94.2 \pm 1.44$ & \textbf{0.670} & $-5.4$ & $+27$ \\
\cellcolor[HTML]{EEEEEE}\ours{} (322$\to$141) & $99.4 \pm 0.37$ & 0.935 & $99.5 \pm 0.36$ & 0.933 & $99.5 \pm 0.37$ & 0.934 & $-0.2$ & $-2$ \\
\midrule
\multicolumn{9}{l}{\emph{322-bus network}} \\
MADDPG & $76.4 \pm 6.03$ & 0.034 & $76.5 \pm 6.04$ & 0.034 & $76.4 \pm 6.02$ & 0.034 & $-17.6$ & $-6$ \\
MATD3 & $78.5 \pm 7.59$ & 0.041 & $78.7 \pm 7.56$ & 0.042 & $78.5 \pm 7.57$ & 0.042 & $-15.5$ & $-30$ \\
T-MADDPG & $88.4 \pm 3.33$ & 0.030 & $88.6 \pm 3.31$ & 0.030 & $88.4 \pm 3.32$ & 0.030 & $-5.6$ & $+6$ \\
T-MATD3 & $86.6 \pm 2.50$ & 0.031 & $86.7 \pm 2.49$ & 0.031 & $86.6 \pm 2.49$ & 0.031 & $-7.4$ & $+3$ \\
TPA-MADDPG & $84.6 \pm 5.16$ & 0.035 & $84.8 \pm 5.15$ & 0.035 & $84.7 \pm 5.15$ & 0.035 & $-9.3$ & $-9$ \\
TPA-MATD3 & $82.8 \pm 2.31$ & 0.034 & $82.7 \pm 2.57$ & 0.034 & $82.5 \pm 2.59$ & 0.034 & $-11.4$ & $-6$ \\
\cellcolor[HTML]{EEEEEE}\ours{} & $\mathbf{94.0} \pm 1.84$ & 0.032 & $\mathbf{94.1} \pm 1.84$ & 0.032 & $\mathbf{94.0} \pm 1.82$ & 0.032 & -- & -- \\
\addlinespace[2pt]
\cellcolor[HTML]{EEEEEE}\ours{} (33$\to$322) & $86.9 \pm 1.48$ & \textbf{0.020} & $87.1 \pm 1.47$ & \textbf{0.020} & $87.0 \pm 1.48$ & \textbf{0.020} & $-7.0$ & $+38$ \\
\cellcolor[HTML]{EEEEEE}\ours{} (141$\to$322) & $88.8 \pm 0.95$ & 0.032 & $89.0 \pm 0.94$ & 0.033 & $89.2 \pm 1.43$ & 0.034 & $-5.0$ & $-3$ \\
\bottomrule
\end{tabular}
\end{table}

We now deploy each \ours{} policy zero-shot on the two networks it was not trained on, which differ from its training network in size, topology, voltage level, and loading. Table~\ref{tab:zeroshot} compares the transfers into 141- and 322-bus networks with the baselines and native \ours{} over the three cycles of 2014. The month and year cycles test whether control degrades in continuous operation, since the policies are trained on 12-hour episodes. We show only the 141- and 322-bus networks because, on the 33-bus network, every method reaches a very high CR on the test episodes (Table~\ref{tab:short}); Table~\ref{tab:gain} shows the transfers into it on these episodes.

Native \ours{} reaches the highest CR in each cycle on both networks, at least 2.8 points above all baselines on the 141-bus network and 5.5 points on the 322-bus network. On the 33-bus network, its CR rounds to 100.0\% in every cycle (Table~\ref{tab:prefix}). For the baselines and native \ours{}, CR in the month cycle is lower than on the test episodes. The difference is due to the days of 2014 rather than the longer horizon: on the 365 one-day episodes, each is within 0.3 points of its month and year results.

Under zero-shot transfer, all six directions reach a mean CR of at least 87.4\% on the test episodes (Table~\ref{tab:gain}). Two of them, 141$\to$322 and 322$\to$141, exceed the CR of all baselines trained on the target network, on the test episodes and in each cycle of 2014. For 141$\to$322, the margin over T-MADDPG is small: 0.3 points on the test episodes and 0.4 to 0.8 points over the cycles. Even the policy trained with six agents on the 33-bus network controls the 141- and 322-bus networks, with 22 and 38 agents. On the 322-bus network, it exceeds four of the six baselines on the test episodes and five in each cycle. On the 141-bus network, it matches MATD3, exceeds TPA, and remains below MADDPG and T-MAAC; the transfer from the 322-bus network, by contrast, is only 0.2 points below the native \ours{}. Of the six directions, 33$\to$322 has the lowest mean CR and 322$\to$33 the lowest CR of a single seed (65.6\%). In Section~\ref{sec:causes}, we trace the weak 322$\to$33 seed to over-injection due to loading.

Policies transferred from the 33-bus network use the least reactive power on both targets, 27 to 38\% less than native \ours{} over the cycles, whereas the transfers from 322- and 141-bus networks use about as much as native \ours{} ($\Delta$QL). As in native control, the month and year CRs of every transfer differ by at most 0.2 points, so continuous operation over a year does not degrade the performance of \ours{}.

For comparison, the released checkpoints of GRAS-AVC \citep{jin2026telemetry}, trained on seven networks that include the 33- and 141-bus networks, reach a CR of 55.0\% on the 322-bus network on the test episodes, and 59.2\% with their AC selector included. The transfers of \ours{} from these two networks reach 87.4\% and 90.3\% (Table~\ref{tab:gras}).

\subsection{Assessing the causes of transfer failures}
\label{sec:causes}

\begin{table}[ht]
\centering
\caption{Self-calibrating action gain results on the 120 test episodes. Bold denotes denotes the best results while $\pm$ is the standard deviation over five seeds. The last column gives the lowest CR without and with the gain.}
\label{tab:gain}
\small
\begin{tabular}{lcccc}
\toprule
 & \multicolumn{2}{c}{CR (\%)} & & \\
\cmidrule(lr){2-3}
Evaluation & Without gain & With gain & $\Delta$ (pp) & Lowest-seed CR (\%) \\
\midrule
\multicolumn{5}{l}{\emph{Over-injecting transfer at the training range}} \\
322$\to$33 & $88.48 \pm 12.63$ & $\mathbf{97.43} \pm 3.28$ & $+8.96$ & 65.6 $\to$ 90.9 \\
\midrule
\multicolumn{5}{l}{\emph{Stress test}} \\
141$\to$33 at the target's range & $70.70 \pm 27.80$ & $\mathbf{99.78} \pm 0.17$ & $+29.08$ & 29.9 $\to$ 99.5 \\
141$\to$322 at the target's range & $53.94 \pm 30.63$ & $\mathbf{95.23} \pm 1.55$ & $+41.28$ & 15.5 $\to$ 92.1 \\
141$\to$33 (trained at 0.8) & $60.07 \pm 41.56$ & $\mathbf{96.05} \pm 6.66$ & $+35.98$ & 0.3 $\to$ 82.8 \\
141$\to$322 (trained at 0.8) & $54.00 \pm 35.86$ & $\mathbf{86.68} \pm 5.72$ & $+32.67$ & 0.9 $\to$ 75.3 \\
\midrule
\multicolumn{5}{l}{\emph{Native control and other transfers}} \\
33 (native) & $100.00 \pm 0.00$ & $100.00 \pm 0.00$ & $+0.00$ & 100.0 $\to$ 100.0 \\
33$\to$141 & $97.42 \pm 0.80$ & $97.43 \pm 0.79$ & $+0.02$ & 96.0 $\to$ 96.0 \\
33$\to$322 & $87.41 \pm 2.03$ & $87.39 \pm 2.01$ & $-0.02$ & 83.6 $\to$ 83.6 \\
141 (native) & $99.99 \pm 0.02$ & $99.99 \pm 0.02$ & $+0.00$ & 99.9 $\to$ 100.0 \\
141$\to$33 & $99.63 \pm 0.72$ & $99.97 \pm 0.05$ & $+0.33$ & 98.2 $\to$ 99.9 \\
141$\to$322 & $90.30 \pm 1.23$ & $90.54 \pm 1.04$ & $+0.24$ & 89.3 $\to$ 89.5 \\
322 (native) & $96.68 \pm 1.70$ & $96.80 \pm 1.49$ & $+0.12$ & 93.3 $\to$ 93.9 \\
322$\to$141 & $99.83 \pm 0.14$ & $99.84 \pm 0.12$ & $+0.01$ & 99.6 $\to$ 99.6 \\
\bottomrule
\end{tabular}
\end{table}

We trace three kinds of transfer failure to their causes: the collapse without ZRO, the failures at the target's action range, and the weak 322$\to$33 transfer. Each intervention changes one candidate cause, and we measure its effect on CR; Appendix~\ref{app:diagnostics} reports the full results. We then evaluate the self-calibrating action gain in native control, on every transfer and on stress tests with excessive commands (Table~\ref{tab:gain}).

\textbf{Scale and reference of the observations.}
The raw measurements of the 322-bus network differ from those of the two feeders in scale and reference: the spread of its powers is more than an order of magnitude smaller, and the phase shifts of upstream transformers raise the mean of its angle to 1.01\,rad, compared with 0.01 and 0.02\,rad on the other feeders. Without ZRO, the transfers from both feeders to the 322-bus network collapse, to 8.6\% and 0.2\% CR (Section~\ref{sec:ablations}). Between the two feeders, whose raw measurements have similar spread, transfer without ZRO maintains a mean CR above 95\%.

\textbf{Action range.}
With the ranges of our networks, taking the range from the target gives $\rho = 4/3$ for the policies trained on the 141-bus network and deployed on either other network, $\rho = 3/4$ for the policies deployed on the 141-bus network, and $\rho = 1$ otherwise. At the target's range ($\rho = 4/3$), the policies trained on the 141-bus network fail on both other networks: their CR is 29 and 36 points lower than at their training range (Table~\ref{tab:diagnostics}). A reduced range ($\rho = 3/4$) costs far less, by 0.9 to 2.1 points, but lowers it on every seed.

\textbf{Persistence.}
The GRU explains why inflated commands are very harmful. In a linearized model, its hidden state, which we call its memory, carries a fraction $\nu$ of each command into the next; fitted to 30 open-loop replays, $\nu$ lies between 0.27 and 0.53. The memory thus amplifies the part of a sustained command that voltage feedback does not correct, and $\rho > 1$ increases the delivered injection further (Proposition~\ref{prop:persistence}). At the target's range, resetting the memory more often recovers more of the lost CR, and resetting it at every step recovers most of it (Table~\ref{tab:diagnostics}). The memory is not harmful in itself: training without it makes transfers less reliable (Section~\ref{sec:ablations}).

\textbf{Loading.}
The 322$\to$33 transfer runs at $\rho =1$, so the range cannot explain it. Policies trained on the 322-bus network inject more as $P_j / S_z$ increases, and the mean of this feature over uncontrolled operation is about seven times larger on the 33-bus network (Appendix~\ref{app:diagnostics}). They therefore over-inject during PV hours. Mapping the 33-bus network's $P_j / S_z$ onto the 322-bus network's mean and spread raises CR to 99.4\%, more than scaling the action range or resetting the memory does (Table~\ref{tab:diagnostics}). The mapping uses statistics of the target's test episodes, so it is an oracle that confirms the cause, not a zero-shot method.

All three causes are quantities whose scale differs between networks: the observations, the action range, and the loading. By contrast, changing how the policy uses the network's structure, by adding line parameters or changing the readout, did not improve transfer consistently (Section~\ref{sec:ablations}).

\textbf{Self-calibrating action gain.}
The gain reduces excessive commands whatever their cause, including the loading, which ZRO does not remove. We evaluate it on 322$\to$33 and on four stress tests that induce excessive commands through the range: the policies trained on the 141-bus network deployed at the target's range ($\rho = 4/3$), and policies trained there with range 0.8 instead of 0.6 and deployed at that range ($\rho = 1$), each on the 33- and 322-bus networks (Table~\ref{tab:gain}). The gain improves every stress test, by at least 29 points, and raises the CR of the lowest seed of each. At the target's range, the policies reach a higher CR with the gain than at their training range without it. On 322$\to$33, it raises CR of the lowest seed from 65.6\% to 90.9\% without using the target's statistics. In native control and on the other five transfers, CR changes by less than 0.4 points, because the rule changes nothing before the first push (Proposition~\ref{prop:gain}~(iv)) and these policies rarely push. The effect is similar in continuous 30-day episodes, a memoryless shield that zeros or scales down every push improves the cases with  excessive commands less than the gain does (Appendix~\ref{app:gain}).

\FloatBarrier

\subsection{Results under topology changes}
\label{sec:reconfiguration}

\begin{table}[!htb]
\centering
\caption{Topology changes on the 120 test episodes of the original and reconfigured 33-bus networks, for \ours{} trained on the original network. Buses are numbered as in \citet{wu1989network}, with the substation as bus 0. CR is the mean $\pm$ standard deviation over five seeds, with the CR of the lowest seed in parentheses; QL is the mean. Shading marks the only version on which the gain changes CR by more than 0.1 points.}
\label{tab:reconfig}
\footnotesize
\setlength{\tabcolsep}{4pt}
\begin{tabular}{llllcccc}
\toprule
& & & & \multicolumn{2}{c}{\ours{}} & \multicolumn{2}{c}{\ours{} with gain} \\
\cmidrule(lr){5-6}\cmidrule(lr){7-8}
Network & Tie closed & Line opened & Zone graph & CR & QL & CR & QL \\
 & & & & {\scriptsize (\%)} & {\scriptsize (MVAr)} & {\scriptsize (\%)} & {\scriptsize (MVAr)} \\
\midrule
Original & -- & -- & -- & $100.00 \pm 0.00$ (99.99) & 0.343 & $100.00 \pm 0.00$ (99.99) & 0.341 \\
\addlinespace[2pt]
One loop & 7--20 & -- & -- & $100.00 \pm 0.00$ (99.99) & 0.331 & $100.00 \pm 0.00$ (99.99) & 0.329 \\
& 8--14 & -- & loop in zone 1 & $100.00 \pm 0.00$ (99.99) & 0.301 & $100.00 \pm 0.00$ (99.99) & 0.300 \\
& 11--21 & -- & -- & $100.00 \pm 0.00$ (100.00) & 0.313 & $100.00 \pm 0.00$ (100.00) & 0.312 \\
& 17--32 & -- & -- & $100.00 \pm 0.00$ (100.00) & 0.319 & $100.00 \pm 0.00$ (100.00) & 0.319 \\
& 24--28 & -- & -- & $100.00 \pm 0.00$ (99.99) & 0.339 & $100.00 \pm 0.00$ (99.99) & 0.337 \\
\addlinespace[2pt]
Radial & 7--20 & 6--7 & zone 1 split & $99.99 \pm 0.02$ (99.96) & 0.316 & $100.00 \pm 0.01$ (99.99) & 0.313 \\
& 8--14 & 13--14 & zone 1 rewired & $100.00 \pm 0.00$ (100.00) & 0.304 & $100.00 \pm 0.00$ (100.00) & 0.303 \\
& 11--21 & 7--8 & zone 1 split & \cellcolor[HTML]{FFF2CC}$96.54 \pm 6.91$ (82.73) & \cellcolor[HTML]{FFF2CC}0.331 & \cellcolor[HTML]{FFF2CC}$99.96 \pm 0.06$ (99.85) & \cellcolor[HTML]{FFF2CC}0.323 \\
& 17--32 & 16--17 & zone 1 split& $100.00 \pm 0.00$ (100.00) & 0.311 & $100.00 \pm 0.00$ (100.00) & 0.311 \\
& 24--28 & 27--28 & zone 4 split & $100.00 \pm 0.00$ (99.99) & 0.337 & $100.00 \pm 0.00$ (99.99) & 0.334 \\
\bottomrule
\end{tabular}
\end{table}

Property~\ref{prop:topo} guarantees that the policy runs on a changed topology; we now test whether it still controls the network. Distribution networks are operated radially and reconfigured by switching: a branch exchange closes a normally open tie line, which forms a loop, and opens another line of that loop to restore radiality \citep{wu1989network}. Without retraining, we deploy the policies trained on the 33-bus network on ten versions of it. The 33-bus network has five tie lines. Closing each one yields five looped versions; completing each closure as a branch exchange yields five radial versions, in which we open the line of the new loop whose opening minimizes the line loss at nominal load without PV. We keep every bus in its original zone, so each agent receives the measurements of the same buses as before; only the zone graphs change, following the lines in service. A closed tie changes a zone graph only when both its ends lie in one zone, as for tie 8--14 within zone 1. Every radial version changes a zone graph, and in four of them the opened line splits a zone graph into two disconnected parts (Table~\ref{tab:reconfig}).

We find that on nine of the ten versions, including three in which a zone graph is split, the policies maintain a CR above 99.9\% in every seed and use no more reactive power than on the original network. The exception is the radial version that closes tie 11--21 and opens line 7--8 (shaded in Table~\ref{tab:reconfig}). Ten of the twelve buses of zone 1 are then cut off from their original supply path and supplied through the tie from bus 21, at the far end of zone 2; on this version, one seed falls to 82.7\%, with overvoltages.

With the self-calibrating action gain, the policies maintain a CR of at least 99.85\% in every seed on all ten versions, including this one, while CR and QL change little on the other nine. With the gain, the same weights thus control all ten looped and radial versions of their training network.

\FloatBarrier

\subsection{Comparison with optimal power flow}
\label{sec:opf}

\begin{table}[!htb]
\centering
\caption{Comparison with OPF on the 120 test episodes. \ours{} runs with the gain, and rows with an arrow are zero-shot transfers. \ours{} values are means over five seeds; OPF involves no training and is run once per episode. $\pm$ is the standard deviation of CR and VOC across seeds for \ours{} and across episodes for OPF. Bold marks the best value in each column for each network.}
\label{tab:opf}
\small
\begin{tabular}{lcccc}
\toprule
Method & CR (\%) & QL (MVAr) & VOC (\%) & VD (p.u.) \\
\midrule
\multicolumn{5}{l}{\emph{33-bus network}} \\
OPF & $\mathbf{100.0} \pm 0.00$ & \textbf{0.174} & $\mathbf{0.00} \pm 0.00$ & 0.015 \\
\cellcolor[HTML]{EEEEEE}\ours{} & $\mathbf{100.0} \pm 0.00$ & 0.341 & $\mathbf{0.00} \pm 0.00$ & \textbf{0.008} \\
\cellcolor[HTML]{EEEEEE}\ours{} (141$\to$33) & $\mathbf{100.0} \pm 0.05$ & 0.644 & $\mathbf{0.00} \pm 0.00$ & 0.010 \\
\cellcolor[HTML]{EEEEEE}\ours{} (322$\to$33) & $97.4 \pm 3.28$ & 0.432 & $0.19 \pm 0.27$ & 0.010 \\
\midrule
\multicolumn{5}{l}{\emph{141-bus network}} \\
OPF & $\mathbf{100.0} \pm 0.00$ & \textbf{0.528} & $\mathbf{0.00} \pm 0.00$ & 0.027 \\
\cellcolor[HTML]{EEEEEE}\ours{} & $\mathbf{100.0} \pm 0.02$ & 0.889 & $\mathbf{0.00} \pm 0.00$ & \textbf{0.008} \\
\cellcolor[HTML]{EEEEEE}\ours{} (33$\to$141) & $97.4 \pm 0.79$ & 0.654 & $0.40 \pm 0.11$ & 0.013 \\
\cellcolor[HTML]{EEEEEE}\ours{} (322$\to$141) & $99.8 \pm 0.12$ & 0.907 & $0.01 \pm 0.01$ & 0.010 \\
\midrule
\multicolumn{5}{l}{\emph{322-bus network}} \\
OPF & $\mathbf{99.6} \pm 2.07$ & \textbf{0.014} & $\mathbf{0.09} \pm 0.47$ & 0.020 \\
\cellcolor[HTML]{EEEEEE}\ours{} & $96.8 \pm 1.49$ & 0.031 & $0.13 \pm 0.04$ & \textbf{0.008} \\
\cellcolor[HTML]{EEEEEE}\ours{} (33$\to$322) & $87.4 \pm 2.01$ & 0.020 & $0.50 \pm 0.13$ & 0.014 \\
\cellcolor[HTML]{EEEEEE}\ours{} (141$\to$322) & $90.5 \pm 1.04$ & 0.032 & $0.43 \pm 0.05$ & 0.013 \\
\bottomrule
\end{tabular}
\end{table}

OPF is a classical, model-based approach to AVC \citep{gan2013optimal}. It requires a network model and the loads and PV generation of every bus at a central controller, and it solves an optimization problem at every step. \ours{} needs none of these at execution; we use OPF as a model-based reference. At every step, it minimizes the active power loss subject to the AC power flow equations, the voltage band, and the reactive power limit of native \ours{}, acting on the exact loads and PV generation of that step without measurement or computation delay (Appendix~\ref{app:opf}). Table~\ref{tab:opf} compares it with \ours{} on the 120 test episodes.

On the 33- and 141-bus networks, OPF keeps all buses within limits at every step, and native \ours{} matches it. On the 322-bus network, native \ours{} is 2.8 points below OPF. There, at 0.44\% of steps, even the OPF finds no solution that keeps all buses within limits, and no \ours{} policy does so at any of these steps (Appendix~\ref{app:opf}); a CR of 100\% is thus likely unattainable there with this reactive power limit.

OPF uses less reactive power than every \ours{} policy in this comparison, 43 to 59\% as much as native \ours{}. \ours{}, in turn, keeps voltages closer to 1\,p.u. Natively, its VD is 29 to 53\% of that of OPF, and every transfer also has a lower VD than OPF. The two pursue different objectives: OPF minimizes power loss and only constrains voltage to the band, whereas the reward of \ours{} penalizes every deviation from 1\,p.u. and weighs it against reactive power.


\subsection{Visualization of daily voltage profiles}
\label{sec:visualization}

\begin{figure}[!htb]
\centering
\includegraphics[width=0.67\linewidth]{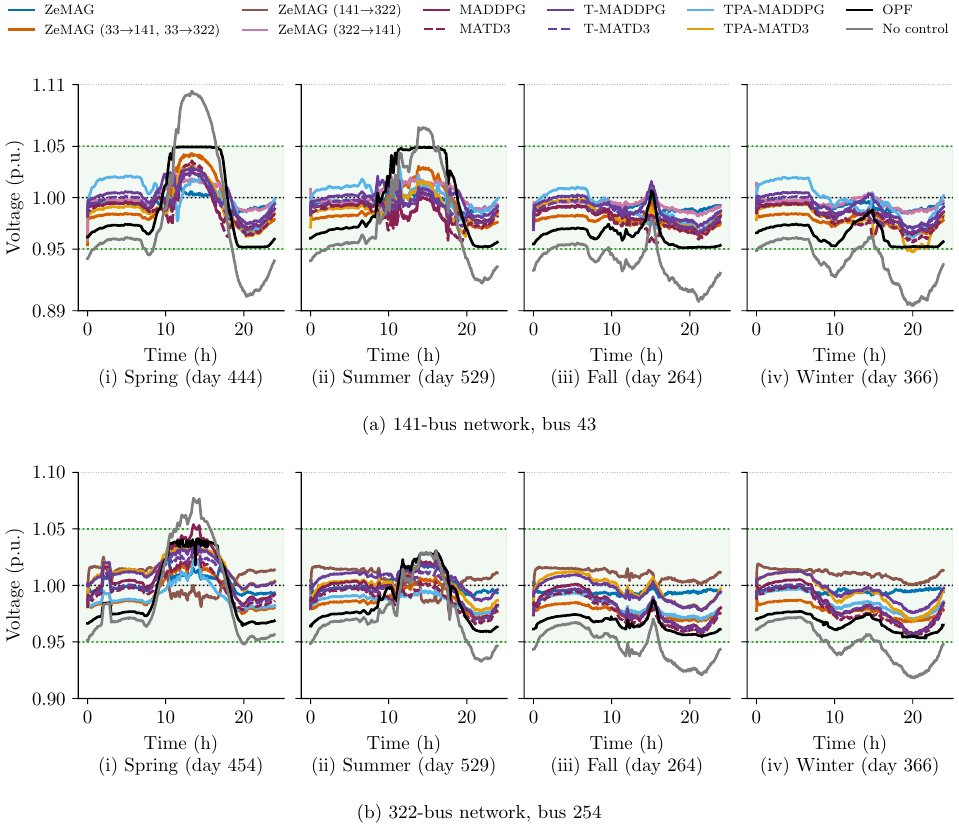}
\caption{Voltage of one bus over one test episode per season, (i) to (iv). Entries with an arrow are zero-shot transfers from the first network to the second, as in the tables, \ours{} runs without the gain. For each learning method, the best performing seed on the 120 test episodes is shown. }
\label{fig:days}
\end{figure}

To show how the policies regulate voltage within a day, which the result tables average over, Figure~\ref{fig:days} plots the voltage of bus 43 of the 141-bus network and bus 254 of the 322-bus network over one test episode per season. Without control, both buses fall below the lower limit on all four days and exceed the upper limit at the PV peak in spring. On bus 43 all controllers keep the voltage within limits except TPA-MATD3, which falls below the lower limit for about an hour in winter. Over the four days, native \ours{} and 322$\to$141 keep it closer to 1\,p.u. than any baseline, whereas 33$\to$141 deviates more than every baseline. Bus 254 shows the same pattern with 141$\to$322 and 33$\to$322, except MADDPG, which exceeds the upper limit, for about 40 minutes in spring. OPF keeps buses within limits but close to them, farther from 1\,p.u. than any other controller, consistent with its objective.

\FloatBarrier
\section{Discussion}
\label{sec:ablations}

Here, we discuss the design choices of \ours{} one at a time. For each choice, we train on the 33- and 141-bus networks with five seeds using the L1 barrier function and evaluate the final weights natively and under both transfers from each training network on the 120 test episodes. Reported results here are averages over five seeds.

\subsection{Does transfer require zone-relative observations?}

To assess whether the agents need inputs that mean the same on every network, we train the policy without ZRO. It then receives voltages in per unit, powers in MW and MVAr, and raw angles, whose scale and reference on the 322-bus network differ from those on the feeders  (Section~\ref{sec:causes}). Without ZRO, the policy learns native control as quickly as \ours{} (Figure~\ref{fig:train-norm}) and matches its native CR (Figure~\ref{fig:abl-norm}). Transfer to the 322-bus network, however, collapses, to 8.6\% CR from the 33-bus network and 0.2\% from the 141-bus network. It is the only ablation in which every seed fails on the transfer. On the other two transfers, removing ZRO changes how much reactive power the policy uses. From the 141- to 33-bus network, it uses less than half the reactive power and loses CR. From the 33- to the 141-bus network, it uses nearly twice the reactive power and gains CR. Transfer to the 322-bus network thus depends on ZRO.

\discussionfigure{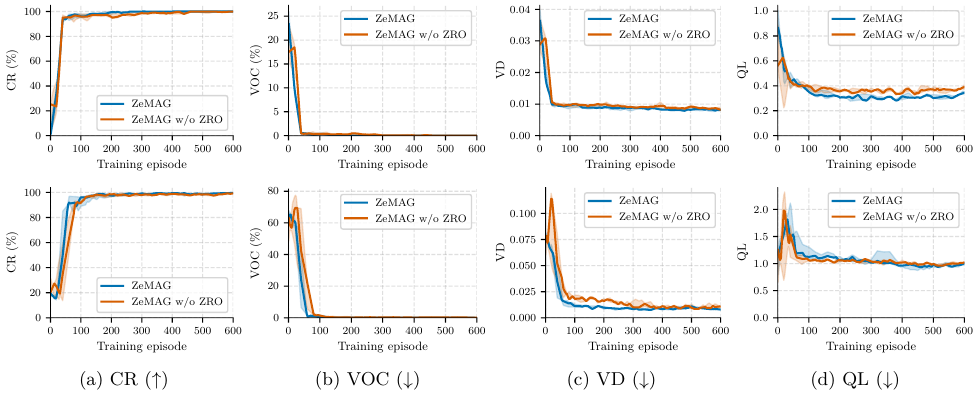}{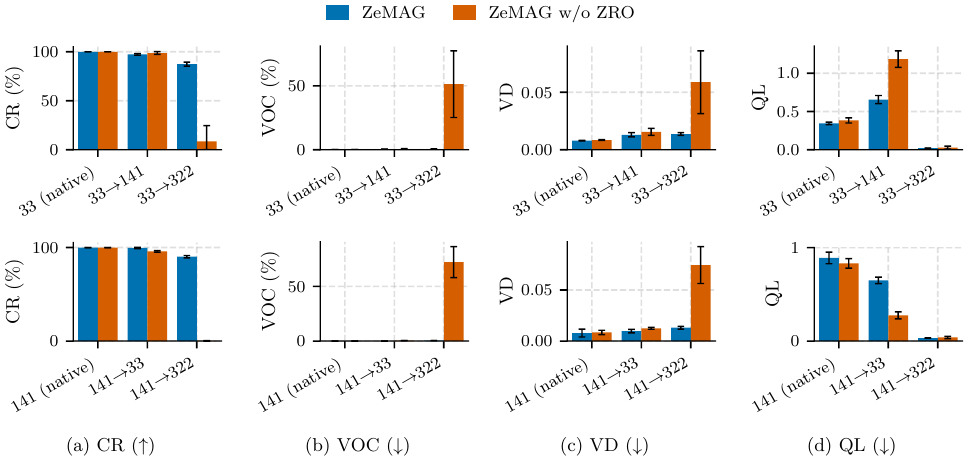}{Training curves of the zone-relative observation ablation (median and 25th to 75th percentile band over five seeds). Top row: trained on the 33-bus network; bottom row: on the 141-bus network.}{fig:train-norm}{Zone-relative observation. \ours{} w/o ZRO receives voltages in per unit, powers in MW and MVAr, and raw angles. Top row: policies trained on the 33-bus network; bottom row: on the 141-bus network.}{fig:abl-norm}
\FloatBarrier

\subsection{What does the recurrent unit contribute?}

The recurrent unit carries information across steps, but its persistence also amplifies inflated commands (Section~\ref{sec:causes}). To see whether it helps transfer overall, we train the policy network without the GRU. It learns native control as quickly as \ours{}, but on the 141-bus network it uses more reactive power throughout training (Figure~\ref{fig:train-gru}). After training, native CR is similar to that of \ours{} (Figure~\ref{fig:abl-gru}), but transfer becomes unreliable: mean CR falls and VOC and VD rise in every transfer, and from the 141-bus network mean CR is about 25 points lower, with a wide spread across seeds. Overall, the recurrent unit helps transfer, although it amplifies inflated commands at the target's range.

\discussionfigure{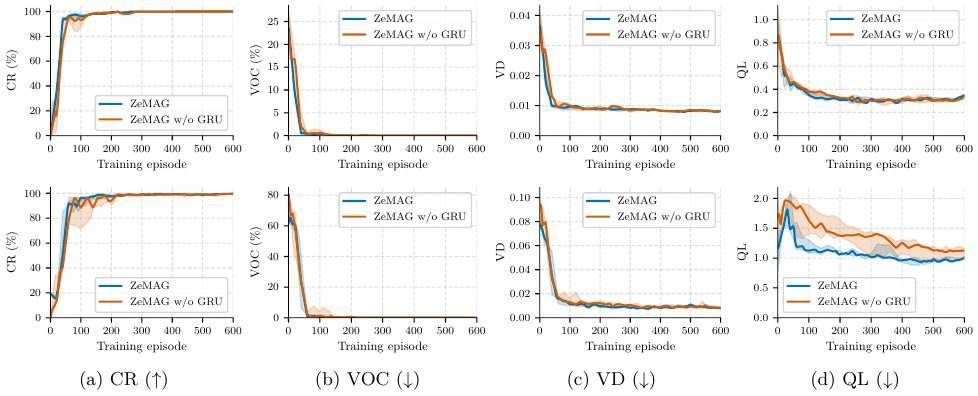}{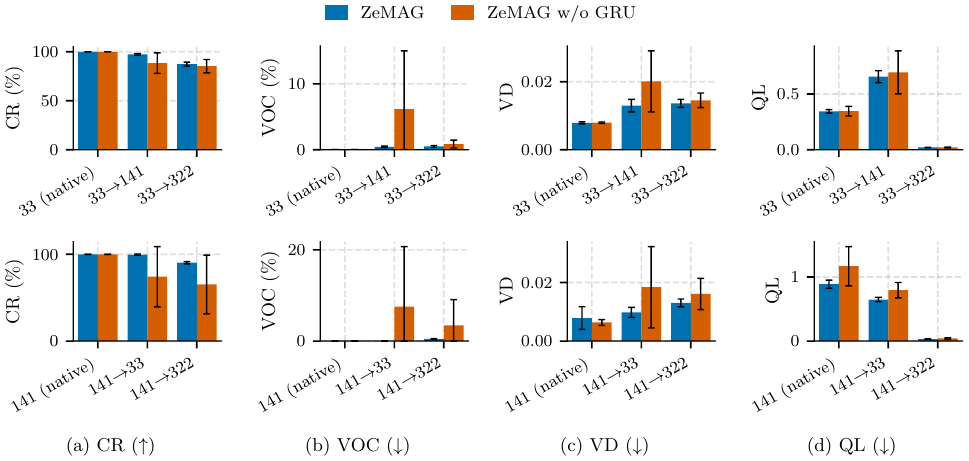}{Training curves of the recurrence ablation (median and 25th to 75th percentile band over five seeds). Top row: trained on the 33-bus network; bottom row: on the 141-bus network.}{fig:train-gru}{Recurrence. \ours{} w/o GRU is \ours{} without the recurrent unit. Top row: policies trained on the 33-bus network; bottom row: on the 141-bus network.}{fig:abl-gru}
\FloatBarrier

\subsection{Do line parameters help transfer?}

The policy network does not use line parameters, so it needs only the connectivity of each zone on a new network. To test whether information on the lines would help transfer, we add line parameters to the GATv2 layers as edge features, either raw (length, resistance, and reactance per km) or on the zone's impedance base (series resistance, reactance, and impedance, in percent). On the 141-bus network, both variants use more reactive power for most of training and vary more across seeds before they converge (Figure~\ref{fig:train-edge}); after training, native CR is similar to that of \ours{} (Figure~\ref{fig:abl-edge}). From the 33-bus network, transfer CR changes little; from the 141-bus network, the mean CR of every transfer falls, by up to 19.8 points. Line parameters thus do not help transfer.

\discussionfigure{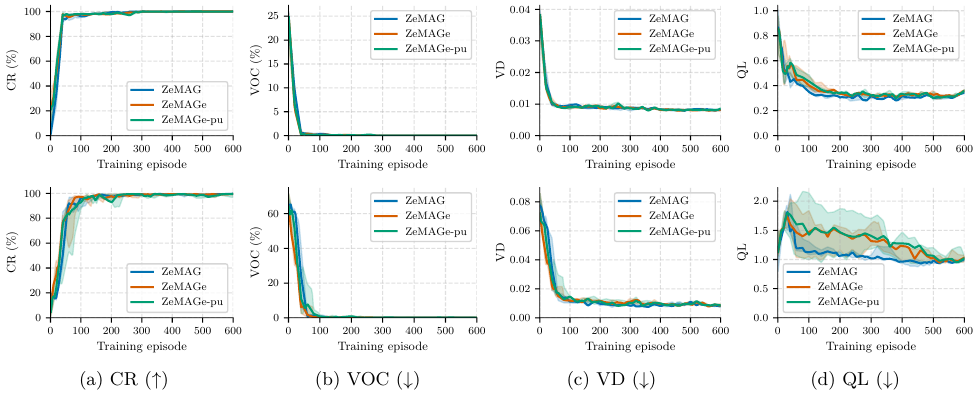}{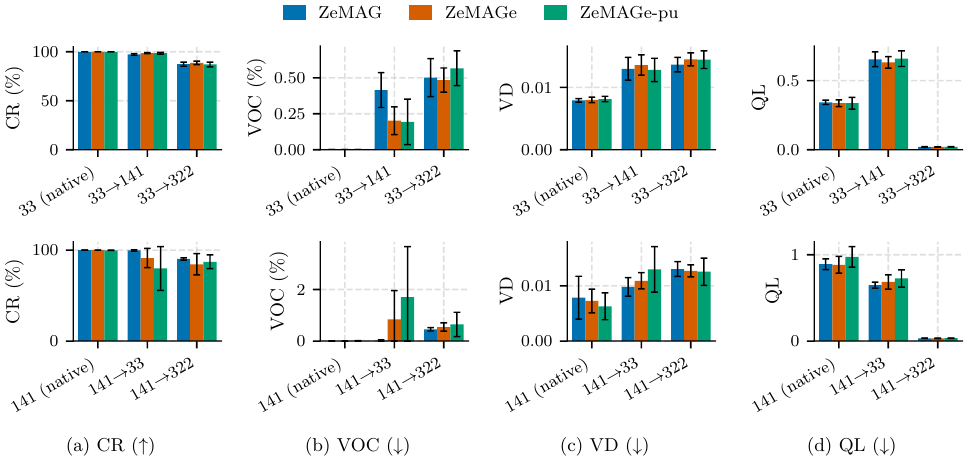}{Training curves of the line-parameter ablation (median and 25th to 75th percentile band over five seeds). Top row: trained on the 33-bus network; bottom row: on the 141-bus network.}{fig:train-edge}{Line parameters as edge features. \ours{}e and \ours{}e-pu add raw and per-unit line parameters to the GATv2 layers. Top row: policies trained on the 33-bus network; bottom row: on the 141-bus network.}{fig:abl-edge}
\FloatBarrier

\subsection{Does the readout anchored at the inverter bus matter?}

Our attention readout contains mean pooling and approximates own-bus reading (Proposition~\ref{prop:readout}). To see whether training benefits from this flexibility, we replace it with each of the two simpler readouts. All three variants learn native control at a similar rate, although on the 141-bus network the variant with mean pooling remains slightly below the other two throughout training (Figure~\ref{fig:train-readout}); after training, native CR is similar to that of \ours{} (Figure~\ref{fig:abl-readout}). Under transfer, no readout is consistently best: own-bus reading is better on 33$\to$141 and worse on 141$\to$322, and it uses more reactive power in all three evaluations of the policies trained on the 33-bus network. Mean pooling remains close to the attention readout, except on 141$\to$322, where its mean CR is 8.0 points lower, with a wide spread across seeds. As with line parameters, the readout matters less for transfer than ZRO.

\discussionfigure{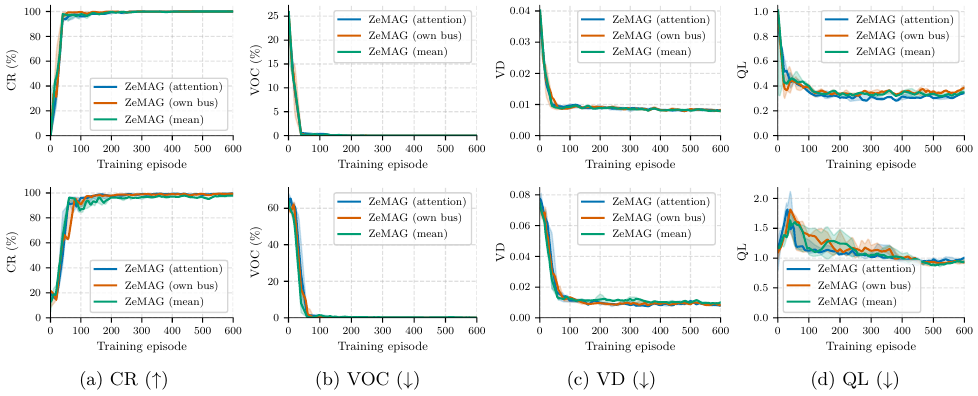}{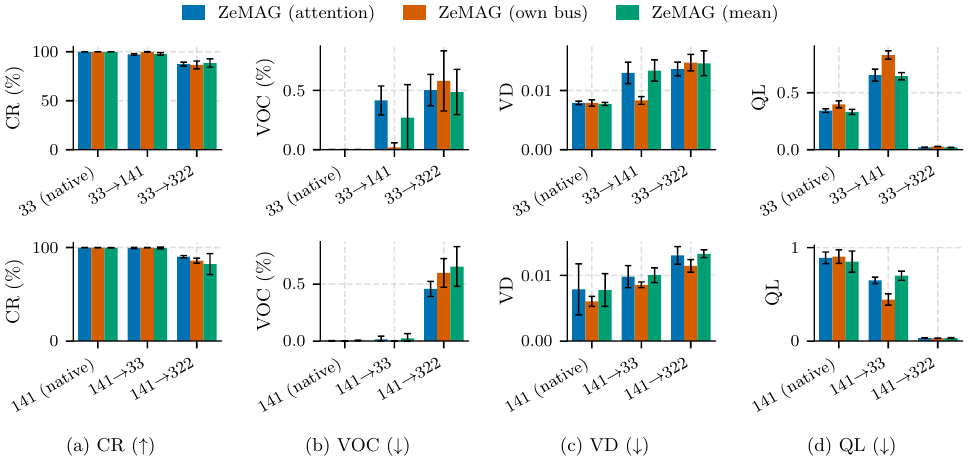}{Training curves of the readout ablation (median and 25th to 75th percentile band over five seeds). Top row: trained on the 33-bus network; bottom row: on the 141-bus network.}{fig:train-readout}{Readout. \ours{} (attention), (own bus), and (mean) use the readout of \eqref{eq:readout}, the embedding of the agent's own bus, and mean pooling. Top row: policies trained on the 33-bus network; bottom row: on the 141-bus network.}{fig:abl-readout}
\FloatBarrier

\subsection{How much does the corrected actor objective matter?}

The original objective is inconsistent with the executed policy (Lemma~\ref{lem:squash}); we measure the consequence with \ours{}$^\dagger$, trained with it. On the 141-bus network, \ours{}$^\dagger$ learns more slowly and plateaus at a lower CR, with wider spread across seeds, whereas on the 33-bus network the curves are close (Figure~\ref{fig:train-prefix}). After training, its native CR on the 141-bus network remains lower (Figure~\ref{fig:abl-prefix}). Over the six transfer directions, the corrected objective raises mean CR in five, including a slight rise on 322$\to$141, and lowers it in one, 322$\to$33, by 5.5 points (Table~\ref{tab:prefix}); Figure~\ref{fig:abl-prefix} omits these two transfers. The largest gain is 17.8 points on 141$\to$322, where \ours{}$^\dagger$ varies widely across seeds ($72.5 \pm 18.7\%$). Over the 2014 cycles, the mean CR of \ours{}$^\dagger$ on 141$\to$322 falls further, to $64.3 \pm 31.6\%$ over the year. Overall, the corrected objective makes transfer more reliable.

\discussionfigure{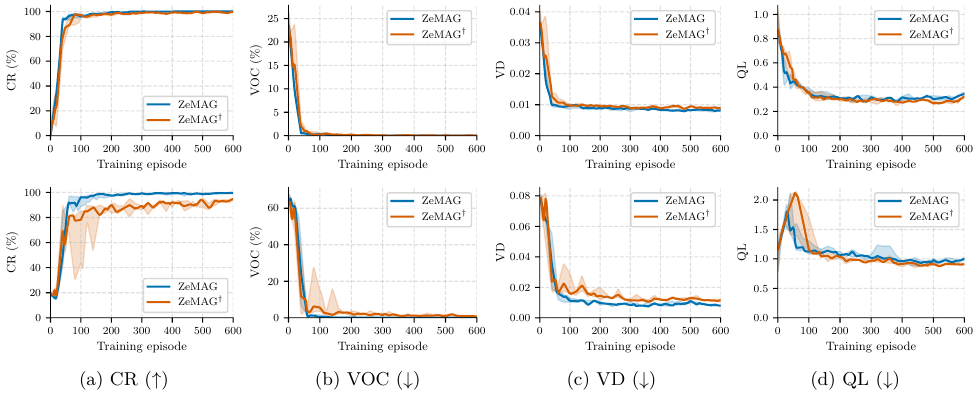}{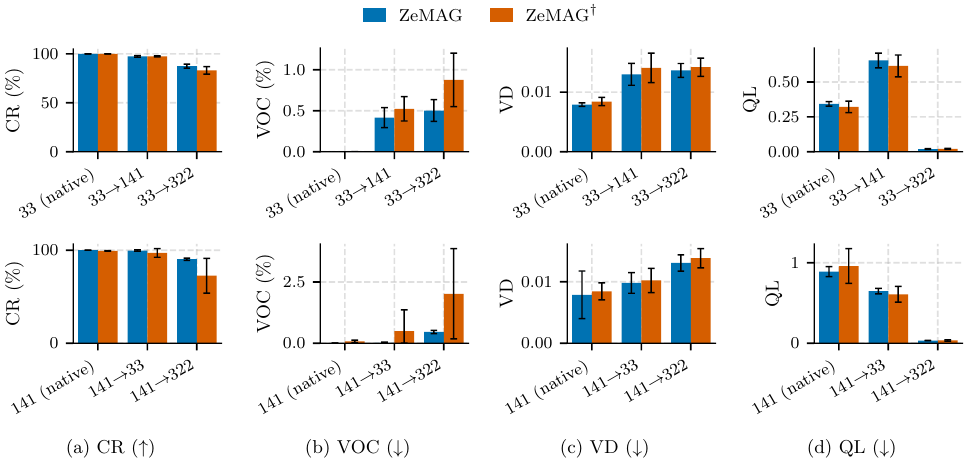}{Training curves of the actor-objective ablation (median and 25th to 75th percentile band over five seeds). Top row: trained on the 33-bus network; bottom row: on the 141-bus network.}{fig:train-prefix}{Actor objective. \ours{}$^\dagger$ is \ours{} trained with the original, unsquashed actor objective. Top row: policies trained on the 33-bus network; bottom row: on the 141-bus network.}{fig:abl-prefix}
\FloatBarrier

\section{Limitations and future work}

\textbf{Limitations.}
Our evidence comes from simulated networks of one benchmark, and each policy is trained on a single network. The load and PV profiles of the three networks are derived from the same measurements  \citep{wang2021multi}, so transfer to networks with data from other regions remains to be tested. Similarly, topology changes were tested with the topology fixed within each episode; switching during an episode, where the hidden state carries over from the previous topology, is untested.

\textbf{Future work.}
The design choices of \ours{} could serve as a basis for a foundation controller for distributed AVC and power systems control in general, where a policy trained on many networks is deployed zero-shot on new ones, or fine-tuned where local data allow. Training on many networks would also expose the policies to different loadings relative to inverter capacity, which caused the over-injection of 322$\to$33, and to more varied zone structures and voltage excursions than a single network offers. We are also excited to see how our approach can be applied to other networked dynamical systems.

\section{Conclusion}

We studied zero-shot transfer of distributed MARL policies for AVC, in which a policy trained on one distribution network is deployed, without fine-tuning or a power flow model, on another that differs from it in both structure and feature distributions. An inductive policy on zone graphs makes such deployment possible but it does not make it succeed: through controlled experiments on the MAPDN benchmark, we traced the failures of transfer to quantities whose scale differs between networks, namely, the observations, the action range, and the loading. \ours{} addresses the first two with zone-relative observations and deployment at the training action range. The self-calibrating action gain we introduced to handle excessive commands that remain, improved every transfer with such commands. Our extensive experiments show that \ours{} matches or exceeds the CR of state-of-the-art MARL methods on the networks it is trained on and transfers in all six transfer directions between them, in both directions between the 141- and 322-bus networks as well as or better than every baseline trained on the target network. In the ablations, transfer to the 322-bus network failed in every seed without the zone-relative observation; recurrence and the corrected actor objective made transfer more reliable while adding line parameters or changing the readout did not consistently improve it. On these networks, whether a policy transferred depended less on how it used the graph than on whether its inputs and actions meant the same thing on every network.

\section*{Author Contributions}
Chijioke Eze: Conceptualization, Methodology, Software, Analysis, and Writing - original draft.  Antonello Monti: Supervision.

\bibliography{bibliography}

@inproceedings{
brody2022attentive,
title={How Attentive are Graph Attention Networks? },
author={Shaked Brody and Uri Alon and Eran Yahav},
booktitle={International Conference on Learning Representations},
year={2022},
url={https://openreview.net/forum?id=F72ximsx7C1}
}

@article{mu2023graph,
  title={Graph multi-agent reinforcement learning for inverter-based active voltage control},
  author={Mu, Chaoxu and Liu, Zhaoyang and Yan, Jun and Jia, Hongjie and Zhang, Xiaoyu},
  journal={IEEE Transactions on Smart Grid},
  volume={15},
  number={2},
  pages={1399--1409},
  year={2023},
  publisher={IEEE}
}

@article{vaswani2017attention,
  title={Attention is all you need},
  author={Vaswani, Ashish and Shazeer, Noam and Parmar, Niki and Uszkoreit, Jakob and Jones, Llion and Gomez, Aidan N and Kaiser, {\L}ukasz and Polosukhin, Illia},
  journal={Advances in Neural Information Processing Systems},
  volume={30},
  year={2017}
}

@inproceedings{xu2024temporal,
  title={Temporal prototype-aware learning for active voltage control on power distribution networks},
  author={Xu, Feiyang and Liu, Shunyu and Qing, Yunpeng and Zhou, Yihe and Wang, Yuwen and Song, Mingli},
  booktitle={Proceedings of the 30th ACM SIGKDD Conference on Knowledge Discovery and Data Mining},
  pages={3598--3609},
  year={2024}
}

@inproceedings{wang2022stabilizing,
  title={Stabilizing voltage in power distribution networks via multi-agent reinforcement learning with transformer},
  author={Wang, Minrui and Feng, Mingxiao and Zhou, Wengang and Li, Houqiang},
  booktitle={Proceedings of the 28th ACM SIGKDD Conference on Knowledge Discovery and Data Mining},
  pages={1899--1909},
  year={2022}
}

@article{wang2021multi,
  title={Multi-agent reinforcement learning for active voltage control on power distribution networks},
  author={Wang, Jianhong and Xu, Wangkun and Gu, Yunjie and Song, Wenbin and Green, Tim C},
  journal={Advances in Neural Information Processing Systems},
  volume={34},
  pages={3271--3284},
  year={2021}
}

@article{devailly2021ig,
  title={{IG-RL}: Inductive graph reinforcement learning for massive-scale traffic signal control},
  author={Devailly, Fran{\c{c}}ois-Xavier and Larocque, Denis and Charlin, Laurent},
  journal={IEEE Transactions on Intelligent Transportation Systems},
  volume={23},
  number={7},
  pages={7496--7507},
  year={2021},
  publisher={IEEE}
}

@article{luo2025domain,
  title={Domain knowledge-enhanced graph reinforcement learning method for Volt/Var control in distribution networks},
  author={Luo, Fengzhang and Wang, Shengyuan and Lv, Yunqiang and Mu, Ranfeng and Fo, Jiacheng and Zhang, Tianyu and Xu, Jing and Wang, Chengshan},
  journal={Applied Energy},
  volume={398},
  pages={126409},
  year={2025},
  publisher={Elsevier}
}

@article{zhang2024physics,
  title={Physics-Informed Multi-Agent deep reinforcement learning enabled distributed voltage control for active distribution network using {PV} inverters},
  author={Zhang, Bin and Cao, Di and Hu, Weihao and Ghias, Amer MYM and Chen, Zhe},
  journal={International Journal of Electrical Power \& Energy Systems},
  volume={155},
  pages={109641},
  year={2024},
  publisher={Elsevier}
}

@inproceedings{sun2026kan,
  title={{KAN}-Enhanced Graph Learning for Active Voltage Control in Dynamic Power Systems},
  author={Sun, Liqian and Xiao, Hang and Qi, Shuhan and Li, Huale and Zhang, Jiajia and Wang, Xuan},
  booktitle={Proc. of the 25th International Conference on Autonomous Agents and Multiagent Systems},
  pages={1397--1405},
  year={2026}
}

@article{lowe2017multi,
  title={Multi-agent actor-critic for mixed cooperative-competitive environments},
  author={Lowe, Ryan and Wu, Yi I and Tamar, Aviv and Harb, Jean and Pieter Abbeel, OpenAI and Mordatch, Igor},
  journal={Advances in Neural Information Processing Systems},
  volume={30},
  year={2017}
}

@article{eze2026graph,
  title={Graph neural network-based multi-agent reinforcement learning for active voltage control: Performance and topology robustness},
  author={Eze, Chijioke and Prakash, Chetan and Monti, Antonello},
  journal={Energy and AI},
  pages={100835},
  year={2026},
  publisher={Elsevier}
}

@article{gao2026data,
  title={Data-driven model-free graph multi-agent deep reinforcement learning for voltage-voltage-ampere reactive control in active distribution networks},
  author={Gao, Fang and Yao, Haotian and Yin, Linfei and Huang, Dejian and Qin, Jiongkai and Gao, Shilin},
  journal={Engineering Applications of Artificial Intelligence},
  volume={168},
  pages={114009},
  year={2026},
  publisher={Elsevier}
}

@article{gao2026topology,
  title={Topology-Aware Graph Reinforcement Learning for Energy Storage Systems Optimal Dispatch in Distribution Networks},
  author={Gao, Shuyi and Orfanoudakis, Stavros and Hou, Shengren and Palensky, Peter and Vergara, Pedro P},
  journal={arXiv preprint arXiv:2603.26264},
  year={2026}
}

@inproceedings{gammelli2021graph,
  title={Graph neural network reinforcement learning for autonomous mobility-on-demand systems},
  author={Gammelli, Daniele and Yang, Kaidi and Harrison, James and Rodrigues, Filipe and Pereira, Francisco C and Pavone, Marco},
  booktitle={2021 60th IEEE Conference on Decision and Control (CDC)},
  pages={2996--3003},
  year={2021},
  organization={IEEE}
}

@article{hamilton2017inductive,
  title={Inductive representation learning on large graphs},
  author={Hamilton, Will and Ying, Zhitao and Leskovec, Jure},
  journal={Advances in Neural Information Processing Systems},
  volume={30},
  year={2017}
}

@article{hu2021updet,
  title={{UPDeT}: Universal multi-agent reinforcement learning via policy decoupling with transformers},
  author={Hu, Siyi and Zhu, Fengda and Chang, Xiaojun and Liang, Xiaodan},
  journal={arXiv preprint arXiv:2101.08001},
  year={2021}
}

@inproceedings{huang2020one,
  title={One policy to control them all: Shared modular policies for agent-agnostic control},
  author={Huang, Wenlong and Mordatch, Igor and Pathak, Deepak},
  booktitle={International Conference on Machine Learning},
  pages={4455--4464},
  year={2020},
  organization={PMLR}
}

@article{levie2021transferability,
  title={Transferability of spectral graph convolutional neural networks},
  author={Levie, Ron and Huang, Wei and Bucci, Lorenzo and Bronstein, Michael and Kutyniok, Gitta},
  journal={Journal of Machine Learning Research},
  volume={22},
  number={272},
  pages={1--59},
  year={2021}
}

@article{ruiz2020graphon,
  title={Graphon neural networks and the transferability of graph neural networks},
  author={Ruiz, Luana and Chamon, Luiz and Ribeiro, Alejandro},
  journal={Advances in Neural Information Processing Systems},
  volume={33},
  pages={1702--1712},
  year={2020}
}

@inproceedings{
xu2020neural,
title={How Neural Networks Extrapolate: From Feedforward to Graph Neural Networks},
author={Keyulu Xu and Mozhi Zhang and Jingling Li and Simon Shaolei Du and Ken-Ichi Kawarabayashi and Stefanie Jegelka},
booktitle={International Conference on Learning Representations},
year={2021},
url={https://openreview.net/forum?id=UH-cmocLJC}
}

@inproceedings{yehudai2021local,
  title={From local structures to size generalization in graph neural networks},
  author={Yehudai, Gilad and Fetaya, Ethan and Meirom, Eli and Chechik, Gal and Maron, Haggai},
  booktitle={International Conference on Machine Learning},
  pages={11975--11986},
  year={2021},
  organization={PMLR}
}

@inproceedings{bevilacqua2021size,
  title={Size-invariant graph representations for graph classification extrapolations},
  author={Bevilacqua, Beatrice and Zhou, Yangze and Ribeiro, Bruno},
  booktitle={International Conference on Machine Learning},
  pages={837--851},
  year={2021},
  organization={PMLR}
}

@article{buffelli2022sizeshiftreg,
  title={{SizeShiftReg}: A regularization method for improving size-generalization in graph neural networks},
  author={Buffelli, Davide and Li{\`o}, Pietro and Vandin, Fabio},
  journal={Advances in Neural Information Processing Systems},
  volume={35},
  pages={31871--31885},
  year={2022}
}

@inproceedings{
li2015gated,
title={Gated graph sequence neural networks},
author={Li, Yujia and Tarlow, Daniel and Brockschmidt, Marc and Zemel, Richard},
booktitle={International Conference on Learning Representations},
year={2016}
}

@article{jin2026telemetry,
  title={Telemetry-Robust Safe Zero-Shot Graph Multi-Agent Reinforcement Learning for Active Voltage Control Across Distribution Feeders},
  author={Jin, Boyin and Sun, Siqi and Zhang, Yun and Zheng, Shang and Yu, Hualong},
  journal={Sensors},
  volume={26},
  number={18},
  pages={5752},
  year={2026},
  publisher={MDPI}
}

@inproceedings{shi2023multi,
  title={Multi-agent reinforcement learning with safety layer for active voltage control},
  author={Shi, Yufeng and Feng, Mingxiao and Wang, Minrui and Zhou, Wengang and Li, Houqiang},
  booktitle={Proceedings of the 2023 International Conference on Autonomous Agents and Multiagent Systems},
  pages={1533--1541},
  year={2023}
}

@inproceedings{qu2024safety,
  title={Safety constrained multi-agent reinforcement learning for active voltage control},
  author={Qu, Yang and Ma, Jinming and Wu, Feng},
  booktitle={Proceedings of the Thirty-Third International Joint Conference on Artificial Intelligence},
  pages={184--192},
  year={2024}
}

@inproceedings{cho2014learning,
  title={Learning phrase representations using {RNN} encoder--decoder for statistical machine translation},
  author={Cho, Kyunghyun and Van Merri{\"e}nboer, Bart and Gul{\c{c}}ehre, {\c{C}}a{\u{g}}lar and Bahdanau, Dzmitry and Bougares, Fethi and Schwenk, Holger and Bengio, Yoshua},
  booktitle={Proceedings of the 2014 conference on empirical methods in natural language processing (EMNLP)},
  pages={1724--1734},
  year={2014}
}

@book{oliehoek2016concise,
  title={A concise introduction to decentralized {POMDPs}},
  author={Oliehoek, Frans A and Amato, Christopher and others},
  volume={1},
  year={2016},
  publisher={Springer}
}

@article{ackermann2019reducing,
  title={Reducing overestimation bias in multi-agent domains using double centralized critics},
  author={Ackermann, Johannes and Gabler, Volker and Osa, Takayuki and Sugiyama, Masashi},
  journal={arXiv preprint arXiv:1910.01465},
  year={2019}
}

@article{turitsyn2011options,
  title={Options for control of reactive power by distributed photovoltaic generators},
  author={Turitsyn, Konstantin and Sulc, Petr and Backhaus, Scott and Chertkov, Michael},
  journal={Proceedings of the IEEE},
  volume={99},
  number={6},
  pages={1063--1073},
  year={2011},
  publisher={IEEE}
}

@inproceedings{gan2013optimal,
  title={Optimal power flow in tree networks},
  author={Gan, Lingwen and Li, Na and Topcu, Ufuk and Low, Steven H},
  booktitle={52nd IEEE conference on decision and control},
  pages={2313--2318},
  year={2013},
  organization={IEEE}
}

@article{jahangiri2013distributed,
  title={Distributed {Volt/VAr} control by {PV} inverters},
  author={Jahangiri, Pedram and Aliprantis, Dionysios C},
  journal={IEEE Transactions on Power Systems},
  volume={28},
  number={3},
  pages={3429--3439},
  year={2013},
  publisher={IEEE}
}

@article{wu1989network,
  title={Network reconfiguration in distribution systems for loss reduction and load balancing},
  author={Baran, Mesut E and Wu, Felix F},
  journal={IEEE Transactions on Power delivery},
  volume={4},
  number={2},
  pages={1401-1407},
  year={1989}
}

@techreport{photovoltaics2018ieee,
    author = {{IEEE}},
    title = {IEEE standard for interconnection and interoperability of distributed energy resources with associated electric power systems interfaces},
    institution = {IEEE},
    type={Standard},
    number={IEEE Std 1547-2018 (Revision of IEEE Std 1547-2003)},
    year = {2018}
}

@article{thurner2018pandapower,
  title={pandapower—an open-source python tool for convenient modeling, analysis, and optimization of electric power systems},
  author={Thurner, Leon and Scheidler, Alexander and Sch{\"a}fer, Florian and Menke, Jan-Hendrik and Dollichon, Julian and Meier, Friederike and Meinecke, Steffen and Braun, Martin},
  journal={IEEE Transactions on Power Systems},
  volume={33},
  number={6},
  pages={6510--6521},
  year={2018},
  publisher={IEEE}
}

@article{wang2007pips,
  title={On computational issues of market-based optimal power flow},
  author={Wang, Hongye and Murillo-Sanchez, Carlos E and Zimmerman, Ray D and Thomas, Robert J},
  journal={IEEE Transactions on Power Systems},
  volume={22},
  number={3},
  pages={1185--1193},
  year={2007},
  publisher={IEEE}
}

@article{zimmerman2011matpower,
  title={{MATPOWER}: Steady-state operations, planning, and analysis tools for power systems research and education},
  author={Zimmerman, Ray Daniel and Murillo-S{\'a}nchez, Carlos Edmundo and Thomas, Robert John},
  journal={IEEE Transactions on Power Systems},
  volume={26},
  number={1},
  pages={12--19},
  year={2011},
  publisher={IEEE}
}

@inproceedings{alshiekh2018safe,
  title={Safe reinforcement learning via shielding},
  author={Alshiekh, Mohammed and Bloem, Roderick and Ehlers, R{\"u}diger and K{\"o}nighofer, Bettina and Niekum, Scott and Topcu, Ufuk},
  booktitle={Proceedings of the AAAI conference on artificial intelligence},
  volume={32},
  year={2018}
}

@article{kirk2023_zero_shot_survey,
  title={A survey of zero-shot generalisation in deep reinforcement learning},
  author={Kirk, Robert and Zhang, Amy and Grefenstette, Edward and Rockt{\"a}schel, Tim},
  journal={Journal of Artificial Intelligence Research},
  volume={76},
  pages={201--264},
  year={2023}
}

@article{barr2015integration,
  title={Integration of distributed generation in the volt/var management system for active distribution networks},
  author={Barr, Johanna and Majumder, Ritwik},
  journal={IEEE Transactions on Smart Grid},
  volume={6},
  number={2},
  pages={576--586},
  year={2015},
  publisher={IEEE}
}

@article{zheng2016fully,
  title={A fully distributed reactive power optimization and control method for active distribution networks},
  author={Zheng, Weiye and Wu, Wenchuan and Zhang, Boming and Sun, Hongbin and Liu, Yibing},
  journal={IEEE Transactions on Smart Grid},
  volume={7},
  number={2},
  pages={1021--1033},
  year={2016},
  publisher={IEEE}
}

@article{zeraati2019voltage,
  title={Voltage quality improvement in low voltage distribution networks using reactive power capability of single-phase {PV} inverters},
  author={Zeraati, Mehdi and Golshan, Mohamad Esmail Hamedani and Guerrero, Josep M},
  journal={IEEE Transactions on Smart Grid},
  volume={10},
  number={5},
  pages={5057--5065},
  year={2019},
  publisher={IEEE}
}

@article{cao2020multi,
  title={A multi-agent deep reinforcement learning based voltage regulation using coordinated {PV} inverters},
  author={Cao, Di and Hu, Weihao and Zhao, Junbo and Huang, Qi and Chen, Zhe and Blaabjerg, Frede},
  journal={IEEE Transactions on Power Systems},
  volume={35},
  number={5},
  pages={4120--4123},
  year={2020},
  publisher={IEEE}
}

@article{cao2021data,
  title={Data-driven multi-agent deep reinforcement learning for distribution system decentralized voltage control with high penetration of {PVs}},
  author={Cao, Di and Zhao, Junbo and Hu, Weihao and Ding, Fei and Huang, Qi and Chen, Zhe and Blaabjerg, Frede},
  journal={IEEE Transactions on Smart Grid},
  volume={12},
  number={5},
  pages={4137--4150},
  year={2021},
  publisher={IEEE}
}

@article{liu2021online,
  title={Online multi-agent reinforcement learning for decentralized inverter-based {Volt-VAR} control},
  author={Liu, Haotian and Wu, Wenchuan},
  journal={IEEE Transactions on Smart Grid},
  volume={12},
  number={4},
  pages={2980--2990},
  year={2021},
  publisher={IEEE}
}

@article{singhal2019real,
  title={Real-time local volt/var control under external disturbances with high {PV} penetration},
  author={Singhal, Ankit and Ajjarapu, Venkataramana and Fuller, Jason and Hansen, Jacob},
  journal={IEEE Transactions on Smart Grid},
  volume={10},
  number={4},
  pages={3849--3859},
  year={2019},
  publisher={IEEE}
}

@article{ba2016layer,
  title={Layer normalization},
  author={Ba, Jimmy Lei and Kiros, Jamie Ryan and Hinton, Geoffrey E},
  journal={arXiv preprint arXiv:1607.06450},
  year={2016}
}

@inproceedings{ioffe2015batch,
  title={Batch normalization: Accelerating deep network training by reducing internal covariate shift},
  author={Ioffe, Sergey and Szegedy, Christian},
  booktitle={International Conference on Machine Learning},
  pages={448--456},
  year={2015},
  organization={PMLR}
}
\bibliographystyle{tmlr}

\appendix

\section{Proofs}
\label{app:formal}

\subsection{Proofs for the policy network}
\label{app:proofs}

\textbf{Proposition~\ref{prop:readout}.}
Let $\ell_j = (\mathbf{W}_Q \mathbf{h}_b)^\top (\mathbf{W}_K \mathbf{h}_j) / \sqrt{d}$ denote the logit of bus $j$, which is linear in $\mathbf{h}_j$. (i) Every logit is 0, so $\omega_j = 1/N$. (ii) If $N = 1$, then $\omega_b =1$ for all parameters. Otherwise, the convex hull of $\{\mathbf{h}_j : j \neq b\}$ is compact and convex and does not contain $\mathbf{h}_b$, so the separating hyperplane theorem gives a unit vector $\mathbf{n}$ with $\mathbf{n}^\top \mathbf{h}_b > \max_{j \neq b} \mathbf{n}^\top \mathbf{h}_j$. Let $\mathbf{W}_Q = \beta\, \mathbf{n} \mathbf{h}_b^\top / \|\mathbf{h}_b\|^2$ with $\beta > 0$, and let $\mathbf{W}_K = \mathbf{I}$. Then $\mathbf{W}_Q \mathbf{h}_b = \beta \mathbf{n}$, so $\ell_j = \beta\, \mathbf{n}^\top \mathbf{h}_j / \sqrt{d}$, and for every $j \neq b$,
\[
\frac{\omega_j}{\omega_b} = \exp(\ell_j - \ell_b) \le \exp\Big(-\frac{\beta}{\sqrt{d}} \big(\mathbf{n}^\top \mathbf{h}_b - \max_{j' \neq b} \mathbf{n}^\top \mathbf{h}_{j'}\big)\Big) \to 0
\quad \text{as } \beta \to \infty.
\]
Hence $\omega_b \to 1$, and with $\mathbf{W}_V = \mathbf{I}$, $\|\mathbf{x} - \mathbf{h}_b\| = \big\|\sum_{j \neq b} \omega_j (\mathbf{h}_j - \mathbf{h}_b)\big\| \le (1 - \omega_b) \max_j \|\mathbf{h}_j - \mathbf{h}_b\| \to 0$. (iii) If $\mathbf{h}_b = \mathbf{0}$, then $\mathbf{W}_Q \mathbf{h}_b = \mathbf{0}$ and every logit is 0. If $\mathbf{h}_b = \sum_{j \neq b} \lambda_j \mathbf{h}_j$ with $\lambda_j \ge 0$ and $\sum_{j \neq b} \lambda_j = 1$, linearity gives $\ell_b = \sum_{j \neq b} \lambda_j \ell_j \le \ell_{j^\ast}$ for some $j^\ast \neq b$, so $\omega_b \le \omega_{j^\ast}$ and, since $\omega_b + \omega_{j^\ast} \le 1$, $\omega_b \le 1/2$. \qed

\textbf{Property~\ref{prop:topo}.}
(i) A GATv2 layer, as in \eqref{eq:gatv2}, computes one score per edge and normalizes the scores over each node's neighborhood, which contains the node itself, so it is defined on any graph, including one with isolated buses, and maps $|\mathcal{V}_z|$ embeddings to $|\mathcal{V}_z|$ embeddings with parameters that do not depend on $|\mathcal{V}_z|$. Layer normalization and the ReLU act per node. The readout in \eqref{eq:readout} computes one score per node of the zone and a weighted sum, which gives a vector in $\mathbb{R}^d$ for any $|\mathcal{V}_z| \ge 1$, and the GRU and the output layer act on vectors of fixed size. No parameter depends on the zone, the number of zones, or the number of agents. (ii) Each GATv2 layer is permutation-equivariant: relabeling the nodes and the edges by $\sigma$ permutes the rows of its output in the same way, because each score depends only on the embeddings of the two endpoints and the normalization runs over each node's neighbors, whatever their labels. Layer normalization and the ReLU preserve equivariance, so $\mathbf{h}^{(L)}$ is permuted by $\sigma$. In the readout, the query is computed from the row of the inverter bus, which is $\sigma(b)$ after relabeling and holds the same embedding; the softmax and the weighted sum run over all nodes of the zone and do not depend on their order. Hence, $\mathbf{x}_m$, and with it the command, is unchanged. \qed

\subsection{Properties of the self-calibrating action gain}
\label{app:gain-props}
\begin{proposition}[Gain properties]
\label{prop:gain}
For $0 < \eta_\downarrow, \eta_\uparrow < 1$ and $0 < k_{\min} \le 1$, the rule in \eqref{eq:gain} satisfies:
\begin{enumerate}[label=(\roman*)]
    \item \emph{Bounded gains:} $k^\pm_t \in [k_{\min}, 1]$ for all $t$.
    \item \emph{Feasible execution:} $\mathrm{sign}(\hat a_t) = \mathrm{sign}(a_t)$ and $|\hat a_t| \le |a_t|$, so the executed reactive power retains the agent's direction and remains within the inverter's capability.
    \item \emph{Direction separation:} $k^+$ is lowered only by injections during an overvoltage and $k^-$ only by absorption during an undervoltage; otherwise each recovers  toward 1. In particular, until the agent first absorbs during an undervoltage, its absorptions are executed in full, including those commanded during an overvoltage, and symmetrically for injections.
    \item \emph{No change without evidence:} on the same episode and with deterministic commands, as in evaluation, the closed loops with and without the gain coincide at every step before the first push by any agent. An episode without such a push is executed exactly as without the gain.
    \item \emph{Time scales:} after $n$ consecutive back-off steps from $k_t$, $k_{t+n} = \max\big(k_{\min}, (1-\eta_\downarrow)^n k_t\big)$, so $k_{\min}$ is reached from 1 in $\lceil \ln k_{\min} / \ln(1 - \eta_\downarrow) \rceil$ steps; after $n$ consecutive recovery steps, $1 - k_{t+n} = (1 - \eta_\uparrow)^n(1 - k_t)$, a half-life of $\ln 2 / (-\ln(1 - \eta_\uparrow))$ steps.
\end{enumerate}
\end{proposition}

\begin{proof}
(i) By induction: $k^\pm_0 = 1 \in [k_{\min}, 1]$, and from $k \in [k_{\min}, 1]$, the back-off gives $\max(k_{\min}, (1 - \eta_\downarrow) k) \in [k_{\min}, 1]$ and the recovery gives $k + \eta_\uparrow (1 - k) \in [k, 1]$. (ii) By (i), $\hat a_t = k a_t$ with $k \in [k_{\min}, 1] \subset (0, 1]$, so $\hat a_t$ has the sign of $a_t$ and $|\hat a_t| \le |a_t| \le 1$; the action map in \eqref{eq:action-map} then keeps the executed reactive power within the capability. (iii) Direct from~\eqref{eq:gain}: each gain starts at 1, is lowered only under its own condition, and otherwise moves toward 1, so it remains 1 until its condition first holds. (iv) Before the first push, every update is a recovery from 1, which leaves $k^\pm = 1$, so $\hat a = a$ and the two closed loops receive identical commands. With the same episodes and no action noise, as in evaluation, the environment is deterministic given the commands, so the trajectories coincide by induction over steps. (v) Iterating the two branches of~\eqref{eq:gain} gives both formulas; in the back-off, $(1 - \eta_\downarrow) k_{\min} \le k_{\min}$, so applying the floor at every step equals applying it once after the $n$ steps.
\end{proof}

\subsection{Recurrent persistence}
\label{app:persistence}

To understand why inflated commands are harmful, we model an agent's command linearly as a memoryless response plus a carried fraction of its previous command, $u_t = f_t + \nu\, u_{t-1}$ with $0 \le \nu < 1$. In open-loop replays, this model fits the contribution of the memory with $R^2$ between 0.87 and 0.99 and $\nu$ between 0.27 and 0.53 (Appendix~\ref{app:diagnostics}). We add a local linear voltage response with a one-step lag, $\delta_t = \delta^0_t + \chi\, \bar a_D\, u_{t-1}$, where $\delta_t$ is the zone's voltage deviation, $\delta^0_t$ its value without the agent's action, and $\chi > 0$ its sensitivity to the delivered fraction of capability. Finally, let the memoryless response be $f_t =f_0 - \kappa\, \delta_t$, where $f_0$ is its value at zero deviation and $\kappa \ge 0$ is the feedback gain.

\begin{proposition}[Persistence and range]
\label{prop:persistence}
\begin{enumerate}[label=(\roman*)] 
    \item \emph{Open loop:} for constant $f_t = f$, $u_t \to f / (1 - \nu)$, so the persistence amplifies the sustained command by $1/(1-\nu)$, and the delivered fraction of capability is $\bar a_D f /(1 -\nu) = \rho\, \bar a_S f / (1 - \nu)$.
    \item \emph{Closed loop:} for constant $\delta^0_t = \delta^0$, $u_t = (f_0 - \kappa \delta^0 )+ (\nu - \kappa \chi \bar a_D)\, u_{t-1}$, with fixed point $u^\ast = (f_0 - \kappa \delta^0) / (1 - \nu + \kappa \chi \bar a_D)$, which is stable if and only if $|\nu - \kappa \chi \bar a_D| < 1$.
\end{enumerate}   
\end{proposition}

\begin{proof}
    (i) The recursion $u_t = f + \nu u_{t-1}$ with $0 \le \nu < 1$ converges to $f / (1 - \nu)$. (ii) Substituting $\delta_t = \delta^0 + \chi \bar a_D u_{t-1}$ into $u_t = f_0 - \kappa \delta_t + \nu u_{t-1}$ gives the stated scalar linear recursion, whose fixed point is as stated and which converges if and only if its coefficient is below 1 in magnitude.
\end{proof}

Persistence multiplies the part of the command that voltage feedback does not correct. In the closed loop, the amplification falls from $1/(1-\nu)$ to $1/(1 - \nu + \kappa \chi \bar a_D)$, and a deployment range larger than the training range ($\rho > 1$) increases the delivered injection further. This mechanism explains the failure of the policies trained on the 141-bus network at the target's range ($\rho = 4/3$), which over-inject. A reduced range ($\rho < 1$) caps the reach, and by (ii) it reduces the steady delivered fraction $\bar a_D u^\ast$ less than in proportion: scaling $\bar a_D$ by $\rho$ scales it by $\rho\, (1 - \nu + \kappa \chi \bar a_D) / (1 - \nu + \kappa \chi \rho\, \bar a_D)$, which lies between $\rho$ and 1 when $\kappa > 0$, because the policy's voltage feedback raises its command. The model is scalar, per agent, and linearized: it ignores the coupling between agents and the nonlinearity of the recurrent unit, and it explains output levels, not the dynamics from step to step. It explains why a transfer over-injects but does not predict transfer performance.

\subsection{Equilibrium of the gain}
\label{app:edge}

To see where the gain settles, consider one injecting agent in the model of Appendix~\ref{app:persistence} with a fixed gain $k \in (0, 1]$, so that the delivered fraction is $\bar a_D k u$. Then $u_t = f_0 - \kappa \delta_t + \nu\, u_{t-1}$ and $\delta_t = \delta^0 + \chi \bar a_D k\, u_{t-1}$, with $\chi > 0$, $\kappa \ge 0$, and $0 \le \nu < 1$. We assume that the exogenous deviation is constant, with $\delta^0 < \delta_{\mathrm{up}} = v_{\mathrm{up}} - 1$, so that the zone is within the band without the agent's injection, and that the loop is stable at $k = 1$, that is, $\kappa \chi \bar a_D < 1 + \nu$.

\begin{proposition}[Equilibrium of the gain]
\label{prop:edge}
\begin{enumerate}[label=(\roman*)]
\item \emph{Stability:} the loop is stable for every $k \in (0, 1]$; lowering the gain never destabilizes it.
\item \emph{Monotonicity:} if $f_0 - \kappa \delta^0 > 0$, the steady deviation $\delta^\ast(k) = \delta^0 + \chi \bar a_D k (f_0 - \kappa \delta^0) / (1 - \nu + \kappa \chi \bar a_D k)$ increases strictly with $k$.
\item \emph{Edge gain:} the uncalibrated loop settles outside the band, $\delta^\ast(1) > \delta_{\mathrm{up}}$, if and only if $\chi \bar a_D (f_0 - \kappa \delta_{\mathrm{up}}) > (1 - \nu)(\delta_{\mathrm{up}} - \delta^0)$. In that case, exactly one $k^\ast \in (0, 1)$ has $\delta^\ast(k^\ast) = \delta_{\mathrm{up}}$, and 
\[
k^\ast \bar a_D = \frac{(1 - \nu)(\delta_{\mathrm{up}} - \delta^0)}{\chi\, (f_0 - \kappa \delta_{\mathrm{up}})} .
\]
\end{enumerate}
\end{proposition}

\begin{proof}
(i) The closed loop is $u_t = (f_0 - \kappa \delta^0) + (\nu -\kappa \chi \bar a_D k)\, u_{t-1}$. Its coefficient is at most $\nu < 1$ for every $k > 0$, since $\kappa \chi \bar a_D k \ge 0$, and above $-1$ if and only if $\kappa \chi \bar a_D k < 1 + \nu$, which holds for all $k \le 1$ once it holds at $k = 1$. (ii) The fixed point is $u^\ast = (f_0 - \kappa \delta^0) / (1 - \nu + \kappa \chi \bar a_D k)$, so $\delta^\ast - \delta^0 = \chi \bar a_D k u^\ast$, whose derivative with respect to $k$ is $\chi \bar a_D (f_0 - \kappa \delta^0)(1 - \nu) / (1 - \nu + \kappa \chi \bar a_D k)^2 > 0$. (iii) With $\Delta = \delta_{\mathrm{up}} - \delta^0 > 0$,
\[
\delta^\ast(k) - \delta_{\mathrm{up}} = \frac{\chi \bar a_D k\, (f_0 - \kappa \delta_{\mathrm{up}}) - (1 - \nu)\Delta}{1 - \nu + \kappa \chi \bar a_D k} .
\]
The denominator is positive because $\nu < 1$ and $\kappa \chi \bar a_D k \ge 0$, so $\delta^\ast(k) - \delta_{\mathrm{up}}$ has the sign of the numerator. At $k = 1$, the numerator is positive if and only if the condition in (iii) holds. Under this condition, $f_0 - \kappa \delta_{\mathrm{up}} > 0$ because $(1 - \nu)\Delta > 0$, so the numerator is linear and strictly increasing in $k$, negative at $k = 0$ and positive at $k = 1$, and vanishes only at $k^\ast = (1 - \nu)\Delta / \big(\chi \bar a_D (f_0 - \kappa \delta_{\mathrm{up}})\big) \in (0, 1)$.
\end{proof}

The condition in (iii) restates the mechanism of Proposition~\ref{prop:persistence}: it is easier to meet with a larger deployment range or stronger persistence. The delivered level at the band edge, $k^\ast \bar a_D$, does not depend on $\bar a_D$. An equilibrium at the edge thus delivers  the same injection whatever the deployment range, which corrects the range ratio without using it. The level is also proportional to $1 - \nu$, so it undoes the amplification by persistence. By (ii) and (iii), a steady push occurs exactly when $k > k^\ast$, and the rule then lowers $k$; otherwise it raises $k$. We simulated this scalar loop under the rule with the selected rates on 1,167 random stable over-injecting cases with $k^\ast \ge 0.25$, so that the gain never reaches its floor. In the long run, the gain stays between $0.699\, k^\ast$ and $1.006\, k^\ast$, the zone is outside the band in a median of 0.7\% of steps (at most 2.1\%), and the voltage exceeds the edge by at most 0.3\% of the uncalibrated excess $\delta^\ast(1) - \delta_{\mathrm{up}}$. The gain therefore stays near the edge gain $k^\ast$ rather than backing off toward its floor. If $k^\ast < k_{\min}$, the gain stays at its floor and the zone remains outside the band, though by less than without the rule, since $\delta^\ast(k_{\min}) < \delta^\ast(1)$ by (ii). This analysis inherits the limits of Proposition~\ref{prop:persistence}: one agent, a scalar linear model, and a constant exogenous input. It explains why the rule improves CR but does not guarantee its behavior on a network of coupled agents.

\textbf{Simulation protocol.}
We draw $\nu$ uniformly from $[0, 0.6]$, $\kappa$ from $[0, 3]$, $\chi$ from $[0.02, 0.2]$, $\delta^0$ from $[-0.03, 0.045]$, and $f_0$ from $[0.05, 1]$, and we draw $\bar a_D$ from $\{0.6, 0.8\}$, with $\delta_{\mathrm{up}} = 0.05$. Of 3,000 draws, 1,167 are stable at $k = 1$, settle outside the band without calibration, and have $k^\ast \ge 0.25$. Each is simulated for 6,000 steps from $u_0 = 0$ and $k_0 = 1$ under the rule with the selected rates, and we compute the statistics over the last 4,000 steps.

\section{Results with the original actor objective}
\label{app:prefix}

Table~\ref{tab:prefix} compares \ours{} and \ours{}$^\dagger$ in native control, which Section~\ref{sec:short} discusses, and on 141$\to$322, 322$\to$33, and 322$\to$141, presented in Section~\ref{sec:ablations}.

\begin{table}[!htbp]
\centering
\caption{Actor objective in native control and on three transfers: \ours{} and \ours{}$^\dagger$, trained with the original, unsquashed objective (Lemma~\ref{lem:squash}), on the 120 test episodes and the 2014 cycles. Means over five seeds; $\pm$ is the standard deviation of CR across seeds. Bold marks the better of the two for each network and transfer.}
\label{tab:prefix}
\footnotesize
\begin{tabular}{lcccccccc}
\toprule
& \multicolumn{2}{c}{Test} & \multicolumn{2}{c}{Day} & \multicolumn{2}{c}{Month} & \multicolumn{2}{c}{Year} \\
\cmidrule(lr){2-3}\cmidrule(lr){4-5}\cmidrule(lr){6-7}\cmidrule(lr){8-9}
Method & CR & QL & CR & QL & CR & QL & CR & QL \\
& {\scriptsize (\%)} & {\scriptsize (MVAr)} & {\scriptsize (\%)} & {\scriptsize (MVAr)} & {\scriptsize (\%)} & {\scriptsize (MVAr)} & {\scriptsize (\%)} & {\scriptsize (MVAr)} \\
\midrule
\multicolumn{9}{l}{\emph{33-bus network}} \\
\cellcolor[HTML]{EEEEEE}\ours{} & $\mathbf{100.0} \pm 0.00$ & 0.343 & $\mathbf{100.0} \pm 0.01$ & 0.352 & $\mathbf{100.0} \pm 0.01$ & 0.351 & $ \mathbf{100.0} \pm 0.01$ &  0.352 \\ 
\ours{}$^\dagger$ & $\mathbf{100.0} \pm 0.01$ & \textbf{0.322} & $99.9 \pm 0.06$ & \textbf{0.327} & $99.9 \pm 0.06$ & \textbf{0.326} & $99.9 \pm 0.06$ & \textbf{0.326} \\
\midrule
\multicolumn{9}{l}{\emph{141-bus network}} \\
\cellcolor[HTML]{EEEEEE}\ours{} & $\mathbf{100.0} \pm 0.02$ & \textbf{0.890} & $\mathbf{99.7} \pm 0.14$ & \textbf{0.907} & $\mathbf{99.7} \pm 0.13$ & \textbf{0.918} & $ \mathbf{99.7} \pm 0.14$ &  \textbf{0.920} \\ 
\ours{}$^\dagger$ & $99.3 \pm 0.29$ & 0.960 & $97.9 \pm 0.56$ & 0.973 & $98.0 \pm 0.55$ & 0.980 & $97.9 \pm 0.57$ & 0.982 \\
\midrule
\multicolumn{9}{l}{\emph{322-bus network}} \\
\cellcolor[HTML]{EEEEEE}\ours{} & $\mathbf{96.7} \pm 1.70$ & 0.031 & $\mathbf{94.0} \pm 1.84$ & 0.032 & $\mathbf{94.1} \pm 1.84$ & 0.032 & $ \mathbf{94.0} \pm 1.82$ &  0.032 \\ 
\ours{}$^\dagger$ & $93.1 \pm 4.53$ & \textbf{0.029} & $89.9 \pm 4.65$ & \textbf{0.029} & $90.0 \pm 4.68$ & \textbf{0.030} & $89.9 \pm 4.64$ & \textbf{0.030} \\
\midrule
 \multicolumn{9}{l}{\emph{141$\to$322}} \\
\cellcolor[HTML]{EEEEEE}\ours{} & $\mathbf{90.3} \pm 1.23$ & \textbf{0.032} & $\mathbf{88.8} \pm 0.95$ & \textbf{0.032} & $\mathbf{89.0} \pm 0.94$ & \textbf{0.033} & $ \mathbf{89.2} \pm 1.43$ &  \textbf{0.034} \\ 
\ours{}$^\dagger$ & $72.5 \pm 18.72$ & 0.034 & $71.4 \pm 19.99$ & 0.034 & $65.0 \pm 31.48$ & 0.035 & $64.3 \pm 31.65$ & 0.035 \\
\midrule
\multicolumn{9}{l}{\emph{322$\to$33}} \\
\cellcolor[HTML]{EEEEEE}\ours{} & $ 88.5 \pm 12.63$ & \textbf{0.463} & $88.9 \pm 12.65$ & \textbf{0.478} & $88.9 \pm 12.65$ & \textbf{0.478} & $88.9 \pm 12.62$ & \textbf{0.479} \\
\ours{}$^\dagger$  & $\mathbf{94.0} \pm 8.62$ & 0.475 & $\mathbf{94.3} \pm 8.07$ & 0.488 & $\mathbf{94.3} \pm 8.05$ & 0.488 & $ \mathbf{94.3} \pm 8.05$ &  0.488 \\ 
\midrule
\multicolumn{9}{l}{\emph{322$\to$141}} \\
\cellcolor[HTML]{EEEEEE}\ours{} & $\mathbf{99.8} \pm 0.14$ & 0.909 & $\mathbf{99.4} \pm 0.37$ & 0.935 & $\mathbf{99.5} \pm 0.36$ & 0.933 & $ \mathbf{99.5} \pm 0.37$ &  0.934 \\ 
\ours{}$^\dagger$ & $ 99.0 \pm 0.88$ & \textbf{0.900} & $97.9 \pm 0.81$ & \textbf{0.919} & $98.0 \pm 0.80$ & \textbf{0.917} & $97.9 \pm 0.81$ & \textbf{0.918} \\
\bottomrule
\end{tabular}
\end{table}

\section{Training algorithm}
\label{app:algorithm}
Algorithm~\ref{alg:training} summarizes the training procedure of \ours{}.

\begin{algorithm}[!htbp]
\caption{\ours{} Training}
\label{alg:training}
\begin{algorithmic}[1]
\State \textbf{Input:} training network; load and PV time series; update interval $F_{\mathrm{u}}$ and target interval $F_{\mathrm{t}}$; gradient steps $E_Q$ and $E_\pi$; soft-update rate $\tau$
\State Initialize the shared actor $\psi$, the shared critic $\vartheta$, the target critic $\vartheta' \leftarrow \vartheta$, and the replay buffer $\mathcal{B}$; set the step counter $T \leftarrow 0$
\State Build the zone graphs $\mathcal{G}_z$, the inverter buses $b_m$, and the zone bases $S_z$ of the training network
\For{each episode}
    \State Reset the environment and the hidden states, $\mathbf{g}_{m,0} \leftarrow \mathbf{0}$
    \For{$t = 1, 2, \dots$ until the episode ends}
        \For{each agent $m$ (shared actor)}
            \State Compute $\boldsymbol{\phi}_j$ for $j \in \mathcal{V}_{z(m)}$ by~\eqref{eq:features} and embed them with the GNN layers
            \State Read out $\mathbf{x}_{m,t}$ by~\eqref{eq:readout}
            \State $\mathbf{g}_{m,t} \leftarrow \mathrm{GRU}(\mathbf{x}_{m,t}, \mathbf{g}_{m,t-1})$ and $\mu_{m,t} \leftarrow \mathbf{w}^\top \mathbf{g}_{m,t} + w_0$
            \State $a_{m,t} \leftarrow \tanh(\mu_{m,t} + \epsilon)$ with standard normal $\epsilon$
        \EndFor
        \State Execute the commands as in \eqref{eq:action-map} and observe $r_t$
        \State Store the transition with the hidden states $\mathbf{g}_{m,t-1}$ and $\mathbf{g}_{m,t}$ in $\mathcal{B}$; $T \leftarrow T + 1$
        \If{$T \bmod F_{\mathrm{u}} = 0$}
            \For{$E_Q$ steps}
                \State Sample a mini-batch and normalize its rewards
                \State $y \leftarrow r + \gamma\, (1 - \mathrm{done})\, Q_{\vartheta'}\big(s', \tanh \mu_\psi(o')\big)$
                \State Update $\vartheta$ by a gradient step on $\big(y - Q_\vartheta(s, a)\big)^2$
            \EndFor
            \For{$E_\pi$ steps}
                \State Sample a mini-batch and update $\psi$ by a gradient step that increases $Q_\vartheta\big(s, \tanh \mu_\psi(o)\big)$
            \EndFor
        \EndIf
        \If{$T \bmod F_{\mathrm{t}} = 0$}
            \State $\vartheta' \leftarrow (1 - \tau)\, \vartheta' + \tau\, \vartheta$
        \EndIf
    \EndFor
\EndFor
\State \textbf{Return} the actor $\psi$
\end{algorithmic}
\end{algorithm}

\section{Hyperparameters}
\label{app:hyper}

Table~\ref{tab:hyper} lists the training hyperparameters of \ours{}, which are the same on all networks except the action range. MADDPG, MATD3, and TPA use the settings of \citet{xu2024temporal}, and T-MAAC those of its public implementation \citep{wang2022stabilizing}; all start from $\tau = 0.1$ and $\lambda_q = 0.01$, the setting of TPA on the 141-bus network (TPA's own setting on the 322-bus network is $\lambda_q = 0.1$). The search over $\{0.01, 0.1\}$ on the 141- and 322-bus networks kept them for every baseline except MADDPG and MATD3 on the 141-bus network, which use $\lambda_q = 0.1$ and $\tau = 0.01$, and T-MADDPG and T-MATD3 on the 322-bus network, which use $\lambda_q = 0.1$ and $\tau = 0.1$; for \ours{}, it kept $\lambda_q = 0.01$ and $\tau = 0.01$.

\begin{table}[!htbp]
\centering
\caption{Training hyperparameters of \ours{}.}
\label{tab:hyper}
\small
\begin{tabular}{ll}
\toprule
Parameter & Value \\
\midrule
Training episodes & 600, of 240 steps (12 hours) each \\
Optimizer & RMSprop \\
Learning rate & $10^{-4}$ for the actor and the critic \\
Discount $\gamma$ & 0.99 \\
Mini-batch & 32 transitions \\
Replay buffer & 5{,}000 transitions \\
Update & every $F_{\mathrm{u}} = 60$ steps: $E_Q = 10$ critic steps, then $E_\pi = 1$ actor step \\
Target critic & soft update with $\tau = 0.01$ every $F_{\mathrm{t}} = 120$ steps \\
Action range $\bar a$ & 0.8, 0.6, and 0.8 on the 33-, 141-, and 322-bus networks, respectively\\
Actor  & $L = 3$ GATv2 layers, $H = 1$ head, $d = 64$; GRU with 64 units \\
Critic & MLP with two hidden layers of 64 units, layer normalization after the first, ReLU \\
\bottomrule
\end{tabular}
\end{table}

\section{Transfer diagnostics}
\label{app:diagnostics}

Table~\ref{tab:diagnostics} lists the interventions behind the diagnosis in Section~\ref{sec:causes}. We discuss their protocols hereunder.

\textbf{Memory resets.} The hidden state of every agent is set to zero every 20, 5, or 1 steps, while the policies trained on the 141-bus network run at the target's range; with a reset at every step, the policy is memoryless.

\textbf{Open-loop replays.} We run 30 replays (two source networks, five seeds, and three evaluation networks). The policy, with its memory reset at every step, runs in a closed loop on 12 test episodes, and its inputs are recorded. The recorded inputs are then fed through the policy without the environment, once with the hidden state carried from step to step and once with it reset at every step. The difference $d_t$ between the two commands is the contribution of the memory. A least-squares fit $d_t = c_1 (V_{b_m, t} - 1) + \nu\, u_{t-1} + c_0$, pooled over agents and steps, gives $\nu$ as the coefficient of the previous command $u_{t-1}$ and $R^2$ as the fit's coefficient of determination, where $V_{b_m, t}$ is the voltage at the agent's inverter bus and $c_1$ and $c_0$ are fitted constants.

\textbf{Feature mapping.} For 322$\to$33, the feature $P_j / S_z$ of every bus is replaced at evaluation by $A\, P_j / S_z + B$. With $\bar p_S, \sigma_S$ and $\bar p_T, \sigma_T$ the mean and standard deviation of $P_j / S_z$ over uncontrolled operation on the 120 test episodes of the source (322-bus) and target (33-bus) network, pooled over the buses of the agents' zones ($\bar p_S = 0.0090$, $\sigma_S = 0.0782$, $\bar p_T = 0.0613$, and $\sigma_T = 0.1380$), the full mapping uses $A = \sigma_S / \sigma_T$ and $B = \bar p_S - A \bar p_T$, the mean-only mapping $A = 1$ and $B = \bar p_S - \bar p_T$, and the spread-only mapping $A = \sigma_S / \sigma_T$ and $B = (1 -A)\bar p_T$.

\begin{table}[!t]
\centering
\caption{Transfer diagnostics on the 120 test episodes: CR under each intervention, mean $\pm$ standard deviation over five seeds. In two rows, the CR of the lowest seed is given in parentheses.}
\label{tab:diagnostics}
\small
\begin{tabular}{lll}
\toprule
Transfer & Intervention & CR (\%) \\
\midrule
\multicolumn{3}{l}{\emph{Action range}} \\
141$\to$33 & target's range ($\rho = 4/3$) & $70.7 \pm 27.8$, (29.9) \\
& training range ($\rho = 1$) & $99.6 \pm 0.7$ \\
141$\to$322 & target's range ($\rho = 4/3$) & $53.9 \pm 30.6$, (15.5) \\
& training range ($\rho = 1$) & $90.3 \pm 1.2$ \\
33$\to$141 & target's range ($\rho = 3/4$) & $95.4 \pm 1.2$ \\
& training range ($\rho = 1$) & $97.4 \pm 0.8$ \\
322$\to$141 & target's range ($\rho = 3/4$) & $99.0 \pm 0.6$ \\
& training range ($\rho = 1$) & $99.8 \pm 0.1$ \\
\midrule
\multicolumn{3}{l}{\emph{Memory resets at the target's range}} \\
141$\to$33 & no reset & $70.7 \pm 27.8$ \\
& reset every 20 steps & $74.7 \pm 22.4$ \\
& reset every 5 steps & $91.5 \pm 8.1$ \\
& reset every step & $100.0 \pm 0.0$ \\
& training range, no reset & $99.6 \pm 0.7$ \\
141$\to$322 & no reset & $53.9 \pm 30.6$ \\
& reset every 20 steps & $59.9 \pm 29.0$ \\
& reset every 5 steps & $72.2 \pm 24.5$ \\
& reset every step & $86.8 \pm 3.0$ \\
& training range, no reset & $90.3 \pm 1.2$ \\
\midrule
\multicolumn{3}{l}{\emph{Loading}} \\
322$\to$33 & none & $88.5 \pm 12.6$ \\
& $P_j / S_z$ mapped onto the source's mean and spread & $99.4 \pm 0.7$ \\
& mean only mapping & $91.9 \pm 12.6$ \\
& spread only mapping & $81.3 \pm 11.3$ \\
& action range 0.6 instead of 0.8 ($\rho = 3/4$) & $91.6 \pm 8.5$ \\
& memory reset at every step & $91.0 \pm 7.7$ \\
\bottomrule
\end{tabular}
\end{table}

\section{Self-calibrating action gain: rate selection and further results}
\label{app:gain}

\textbf{Rate selection.}
The rates were selected on 12 episodes outside the test set, one per month. Starting from  initial rates $k_{\min} = 0.2$, $\eta_\uparrow = 0.005$, and $\eta_\downarrow = 0.1$, we evaluated eleven variants: each rate changed alone ($k_{\min} \in \{0.1, 0.4\}$, $\eta_\uparrow \in \{0.002, 0.02\}$, $\eta_\downarrow \in \{0.05, 0.2, 0.3, 0.5\}$) and $k_{\min} = 0.1$ and  $\eta_\uparrow = 0.002$ combined with $\eta_\downarrow \in \{0.2, 0.3, 0.5\}$. Two criteria were fixed in advance: a significant paired improvement across checkpoints ($p < 0.05$) that raises the CR of the lowest seed of every case with excessive commands and a mean change of at least $-1$ point in native control and on other transfers. Among the rates meeting both, we selected those with the largest mean improvement on the cases with excessive commands.

\textbf{Memoryless shield.}
Like a shield \citep{alshiekh2018safe}, which corrects an action only when it would violate a safety specification, this baseline corrects only the commands that fail the push test of \eqref{eq:gain}, at every step and without state: a command that pushes its zone further outside the band is set to zero, or scaled by 0.2, and every other command is executed in full. On the 12 selection episodes, the two variants improve the cases with excessive commands by 17 to 18 points on average, compared with 29 for the gain.

\textbf{Further results.}
With the selected rates, the executed gain, averaged over agents and steps of the test episodes, is 0.997 in native control and on the other transfers, compared with 0.948 on the cases with excessive commands. In continuous 30-day episodes in January, April, July, and October 2014, in which the gains reset only at the start, the gain with the selected rates changes CR by $+8.8$ to $+42.3$ points on the cases with excessive commands and by $-0.15$ to $+0.24$ points in the native control and on the other transfers.

\section{Evaluation of GRAS-AVC}
\label{app:gras}
GRAS-AVC \citep{jin2026telemetry} trains one centralized graph policy on seven networks, among them the 33- and 141-bus networks, with 24-step episodes, and deploys it on the 322-bus network, which it never saw during training. We evaluate its five released checkpoints unchanged with its own evaluation code on the 120 test episodes of the 322-bus network under our protocol (Section~\ref{sec:setup}), with the action range of 0.8 that MAPDN uses on this network \citep{wang2021multi}. Its environment is that of MAPDN: with the same evaluation seed and no control, it gives the same VOC as ours at every step of the test episodes. Under its own nine-window protocol, its code reproduces the VOC that it reports: 8.2\% without and 6.7\% with its AC selector. 

Table~\ref{tab:gras} shows the results. GRAS-AVC raises CR from 35.5\% without control to 55.0\%, and to 59.2\% with its AC selector, which requires the target's network model and executes droop control at 28\% of the steps. It uses less reactive power than \ours{} but its VOC is 8 to 12 times that of the transfers of \ours{}.

\begin{table}[!htbp]
\centering
\caption{Zero-shot control of the 322-bus network on the 120 test episodes, with no control and native \ours{} for reference. \ours{} runs without the gain. Means over five seeds and, for GRAS-AVC, over its five released checkpoints; $\pm$ is the standard deviation of CR and VOC across them.}
\label{tab:gras}
\small
\begin{tabular}{lcccc}
\toprule
Method & CR (\%) & QL (MVAr) & VOC (\%) & Lowest-seed CR (\%) \\
\midrule
No control & 35.5 & 0.000 & 16.06 & -- \\
GRAS-AVC & $55.0 \pm 5.01$ & 0.016 & $5.46 \pm 0.40$ & 49.3 \\
GRAS-AVC with AC selector & $59.2 \pm 6.61$ & 0.014 & $3.96 \pm 1.00$ & 51.0 \\
\ours{} (33$\to$322) & $87.4 \pm 2.03$ & 0.020 & $0.50 \pm 0.13$ & 83.6 \\
\ours{} (141$\to$322) & $90.3 \pm 1.23$ & 0.032 & $0.46 \pm 0.07$ & 89.3 \\
\ours{} (native) & $96.7 \pm 1.70$ & 0.031 & $0.13 \pm 0.05$ & 93.3 \\
\bottomrule
\end{tabular}
\end{table}
\FloatBarrier

\section{Optimal power flow implementation details}
\label{app:opf}

At every step, with the loads and PV generation of that step, the OPF of Section~\ref{sec:opf} solves 
\begin{equation}
\begin{aligned}
\min_{q_1, \dots, q_M} \quad & P_{\mathrm{grid}} \\
\text{subject to} \quad & \tilde V_j \textstyle\sum_{k \in \mathcal{V}} \overline{Y_{jk} \tilde V_k} = -(P_j + \mathrm{i}\, Q_j) \quad \forall j \in \mathcal{V} \setminus \{0\}, \\
& \tilde V_0 \textstyle\sum_{k \in \mathcal{V}} \overline{Y_{0k} \tilde V_k} = P_{\mathrm{grid}} + \mathrm{i}\, Q_{\mathrm{grid}}, \qquad \tilde V_0 = 1, \\
& v_{\mathrm{lo}} + 10^{-4} \le V_j \le v_{\mathrm{up}} - 10^{-4} \quad \forall j \in \mathcal{V}, \\
& |q_m| \le \bar a \sqrt{S_m^2 -p_m^2} \quad \forall m \in \mathcal{M},
\end{aligned}
\end{equation}
where $\tilde V_j = V_j e^{\mathrm{i} \theta_j}$ is the complex voltage of bus $j$, $Y_{jk}$ is entry $(j, k)$ of the bus admittance matrix of the lines and transformers and the overline denotes the complex conjugate. The reactive power limit uses the network's action range $\bar a$, so it is the limit of native \ours{}. The net demands of Section~\ref{sec:avc} are $P_j = P^{\mathrm{L}}_j - \sum_{m:\, b_m = j} p_m$ and $Q_j = Q^{\mathrm{L}}_j - \sum_{m:\, b_m = j} q_m$, where $P^{\mathrm{L}}_j$ and $Q^{\mathrm{L}}_j$ are the active and reactive load demands of bus $j$. $P_{\mathrm{grid}}$ and $Q_{\mathrm{grid}}$
are the active and reactive power drawn from the upstream grid at the substation bus 0, which has no load or inverter on our networks. The loads and the PV active powers $p_m$ are fixed, so minimizing $P_{\mathrm{grid}}$ minimizes the active power loss in the lines and transformers. The band is tightened by $10^{-4}$\,p.u. so that the solver's constraint tolerance of $5 \times 10^{-6}$ cannot leave a bus just outside it: without this margin, the lowest bus voltage at steps where the lower limit binds is 2 to $5 \times 10^{-6}$\,p.u. below 0.95\,p.u., and CR counts these steps as outside the band. As in the environment, line and transformer loading are not constrained. The environment executes the resulting setpoint $q_m$ in the same way as a policy's commands.

We solve the problem with the AC OPF of pandapower \citep{thurner2018pandapower}, the power flow library on which the MAPDN environment is built. pandapower solves it with PIPS, a primal-dual interior-point method ported  from the interior-point solver \citep{wang2007pips} of MATPOWER \citep{zimmerman2011matpower}, with its default tolerances. The solver is initialized with a flat start (all voltages at 1\,p.u., all angles at zero) or a power flow solution, and with the other if it fails. The admittance matrix neglects the transformer phase shifts of the 322-bus network: the networks are radial, so a phase shift rotates every voltage angle downstream of its transformer by the same amount and does not change any voltage magnitude or power flow \citep{thurner2018pandapower}, and with the shifts the solver does not converge on that network. If the solver finds no solution, the band is widened in steps from 0.01 to at most 0.12\,p.u.\ until it finds one. This happens at 0.44\% of the steps of the 322-bus network (251 steps in 9 of the 120 test episodes) and never on the other two networks; every step is solved. 

The MATPOWER-based OPF of the public MAPDN implementation \citep{wang2021multi} does not converge at 14.4\% of the steps of the 322-bus network under our protocol, which is why we do not use it. On the 33- and 141-bus networks, where it converges at every step, it agrees with our OPF at full capability ($\bar a =1$): both reach a CR of 100\%, and the QL of our OPF is 2.7\% and 4.1\% lower.

\end{document}